\documentclass[letterpaper,twocolumn]{article}
\usepackage[letterpaper,top=.75in,bottom=1.25in,left=.75in,right=.75in,
  columnsep=.375in]{geometry}
\usepackage[T1]{fontenc}
\usepackage{times}
\usepackage{amsmath,amssymb,amsthm}
\usepackage{graphicx,booktabs,multirow,xcolor}
\usepackage{caption,subcaption}
\usepackage{enumitem,float,placeins}
\usepackage[hyphens]{url}
\usepackage{natbib}
\usepackage[hidelinks]{hyperref}

\setcitestyle{aysep={}}
\AtBeginDocument{\let\cite\citep}

\theoremstyle{definition}
\newtheorem{assumption}{Assumption}
\theoremstyle{plain}
\newtheorem{lemma}{Lemma}
\newtheorem{theorem}{Theorem}
\newtheorem{proposition}{Proposition}

\floatstyle{ruled}
\newfloat{algorithm}{tbp}{loa}
\floatname{algorithm}{Algorithm}

\title{\bfseries DiZO: Sample-Heterogeneity-Aware Direction Reweighting for\\ Zeroth-Order Fine-Tuning of Large Language Models}
\author{Jinxiong Xu\textsuperscript{\rm 1},
    Rui Xu\textsuperscript{\rm 1},
    Shuyu Yin\textsuperscript{\rm 1},
    Wei Wang\textsuperscript{\rm 2},
    Bingwei Hui\textsuperscript{\rm 2},
    Peilin Liu\textsuperscript{\rm 1},
    Fei Wen\textsuperscript{\rm 1}\thanks{Corresponding author.}\\[0.5ex]
\normalsize \textsuperscript{\rm 1}Shanghai Jiao Tong University, Shanghai, China \\
\normalsize \textsuperscript{\rm 2}National University of Defense Technology, Changsha, China \\
\normalsize \{xujinxiong, rui\_xu, shuyu.yin, liupeilin, wenfei\}@sjtu.edu.cn \\
\normalsize \{huibingwei07, wwang\}@nudt.edu.cn}
\date{}

\begin{document}

\maketitle

\begin{abstract}
Fine-tuning large language models (LLMs) with backpropagation incurs prohibitive memory cost, limiting its deployment on resource-constrained edge devices. Zeroth-order (ZO) optimization has emerged as a memory-efficient alternative, as it avoids storing activations and estimates gradients only through forward computation. However, existing ZO methods typically treat all perturbation directions uniformly, despite the fact that different directions can exhibit different optimization reliability under limited query budgets. In this paper, we propose DiZO, a direction reweighting method for ZO optimization. DiZO exploits the per-sample finite-difference matrix induced by multiple perturbation directions to estimate both sample difficulty and directional inconsistency. It first uses cross-direction variance to identify hard and easy examples. Then, it estimates descent signals from hard examples and directional noise from easy examples to compute a signal-to-noise-ratio (SNR) score for each perturbation direction. These scores are used to reweight randomized ZO gradient estimation, which emphasizes directions with low sample-induced inconsistency. Extensive experiments on RoBERTa, OPT and Llama3 models demonstrate that DiZO improves fine-tuning performance over strong ZO baselines while maintaining the memory efficiency of ZO optimization. 
\end{abstract}
\noindent\textbf{Code} --- \url{https://github.com/Xjxlock/DiZO.git}\par\medskip

\section{Introduction}
Fine-tuning large language models (LLMs) has become a standard paradigm for adapting pretrained models to downstream tasks. However, backpropagation-based fine-tuning incurs substantial memory cost, which becomes especially prohibitive as model sizes grow to tens of billions of parameters. 
For instance, full-parameter AdamW fine-tuning of Llama 3-8B~\cite{grattafiori2024llama} on SST-2 in FP16 consumed over 80 GiB of aggregate GPU memory at peak.

A common remedy is parameter-efficient fine-tuning (PEFT), such as Prefix-Tuning \citep{li2021prefix}
and low-rank adaptation \citep{hu2022lora,Zhao2024GaLoreML}, which updates only a small subset of parameters. Nevertheless, the memory cost of PEFT with first-order (FO) optimization methods can still be several times larger than inference memory, since FO methods require maintaining not only model parameters, gradients, and optimizer states, but also activations.

Zeroth-order (ZO) optimization provides a much more memory-efficient alternative for LLM fine-tuning, which estimates descent directions using only forward evaluations. Recent work has shown that ZO fine-tuning can reduce memory usage substantially while preserving competitive downstream performance \citep{malladi2023fine}. Nevertheless, ZO optimization remains much less effective compared with first-order (FO) methods. The variance of the ZO gradient estimator scales as $O(d/q)$, where $d$ is the parameter dimension and $q$ is the number of perturbations \citep{nesterov_random_2017}. In high-dimensional parameter spaces, the number of available perturbation directions is typically far smaller than the parameter dimension, which makes randomized ZO gradient estimates highly noisy.To address this challenge of applying ZO optimization to LLM fine-tuning, a number of methods have been proposed to reduce the estimation variance and improve the optimization stability \cite{zhang2024revisiting, chenenhancing, gautam2024variance, zhaosecond}.

Though much progress has been made, most existing methods treat perturbation directions uniformly. Given multiple random directions, they typically average the corresponding finite differences to construct a gradient estimate. While simple, this strategy ignores an important fact: \textbf{not all perturbation directions are equally reliable}. Some directions may provide strong task-relevant descent signals, while others may mainly reflect sample-induced noise. Under a limited perturbation budget, uniformly averaging such directions can dilute useful signals and amplify noisy ones. A natural question arises: \textbf{\emph{Can we identify more reliable perturbation directions using only ZO information?}}

In this paper, we answer this question by exploiting the per-sample finite-difference matrix generated by multiple queries. We observe that the per-sample loss differences produced by multi-queries contain more information that implicitly reflects both the \textbf{difficulty of individual examples} and the \textbf{reliability of different perturbation directions}. 

Based on this insight, we propose DiZO, a direction reweighting method with sample heterogeneity for ZO optimization. DiZO uses cross-direction variations to identify hard and easy examples within each mini-batch. Then, hard examples are used to estimate task-informative descent signals, while easy examples are used to measure directional consistency. They are combined into a
direction-wise signal-to-noise ratio (SNR) score, which is used to reweight the directions. As a result, DiZO emphasizes perturbation directions that are both informative and reliable, which improves ZO fine-tuning performance while preserving its forward-only, memory-efficient nature.

The main contributions are as follows:
\begin{itemize}
    \item 
    We identify that the per-sample finite-difference matrix in multi-query ZO optimization contains useful information about both sample difficulty and directional reliability.
    \item 
    We propose DiZO, a ZO fine-tuning method that utilizes a direction-wise SNR-based direction-reweighting strategy to improve the stability and informativeness of randomized ZO gradient estimates.
    \item 
    Experiments on RoBERTa, OPT and Llama3 models demonstrate that DiZO improves ZO fine-tuning performance over strong baselines.
\end{itemize}

Unlike prior methods that accelerate ZO fine-tuning mainly through adaptive direction sampling \citep{zhaosecond}, adaptive learning-rate normalization \citep{dang2025fzoo}, sparse or low-rank perturbation \citep{chenenhancing,liu2026sparse}, DiZO adaptively reweights the sampled perturbation directions themselves based on per-example finite-difference heterogeneity. 
% To the best of our knowledge, our work is the first to use per-example finite-difference heterogeneity for within-step direction reweighting in ZO LLM fine-tuning.

\section{Related Work}
\subsection{First-Order (FO) Fine-tuning of LLMs}
FO optimizers, such as Adam \cite{kingma2014adam} and AdamW \cite{loshchilov2017decoupled}, are widely used for training and fine-tuning LLMs.
To reduce the memory cost, parameter-efficient fine-tuning (PEFT) has recently been extensively studied, including lightweight-module-based approaches \cite{Houlsby2019ParameterEfficientTL,hu2022lora,Zhao2024GaLoreML} and prompt-based approaches \cite{autoprompt:emnlp20,gao-etal-2021-making,lester-etal-2021-power,liu-etal-2022-p,li2021prefix}.
However, most of them still rely on BP and therefore require storing intermediate activations, which still incurs substantial memory cost.

\subsection{Zeroth-Order Optimization}
ZO optimization estimates descent directions through function queries, which makes it suitable for settings where BP is unavailable or memory-intensive. 
ZO methods have been widely explored for gradient-free learning \cite{ghadimi2013stochastic}.
% , covering black-box robustness and attack scenarios \cite{zhao2019design,ilyas2018black,chen2017zoo}, 
% model search and adaptation \cite{gu2021optimizing,wang2022zarts,tsai2020transfer}, 
% and privacy-sensitive or sequential learning tasks \cite{zhangdpzero,vemula2019contrasting}.
Despite their appeal, standard ZO estimators suffer from dimension-dependent high estimation variance \cite{nesterov2017random,duchi2015optimal,ghadimi2013stochastic}. 
To improve ZO gradient estimation, prior works have explored several complementary directions, including effective-dimension reduction via sparse or restricted perturbations \cite{wang2018stochastic,CHEN_deepzero},  variance reduction  \cite{liu2018zeroth,ji2019improved}, and the incorporation of historical or structural priors \cite{cheng2021convergence,singhal2023guess}.

\subsection{Zeroth-Order Fine-Tuning of LLMs}

MeZO \cite{malladi2023fine} first shows that LLMs can be fine-tuned with an inference-level memory budget via forward-only ZO gradient estimation. Subsequent studies primarily address the high variance and slow convergence of ZO optimization in high-dimensional LLMs \cite{zhang2024revisiting}. A first group of methods reduces the effective search space. Low-rank approaches, such as LOZO \cite{chenenhancing} and TeZO \cite{sun2025tezo}, exploit low-rank structures across parameter or temporal dimensions. Sparse-update methods further reduce dimensionality by fine-tuning sensitive parameters \cite{guozeroth}, magnitude-selected subsets \cite{liu2026sparse}, layer-wise sparse parameters \cite{wang2024simultaneous}, or tensorized adapters \cite{yang2024adazeta}. A second group improves the quality of ZO estimation and optimization dynamics, including variance-reduced updates \cite{gautam2024variance}, momentum-based perturbation and multi-query estimation \cite{jiang2024zo,peng2025muzo}, and curvature-aware or Hessian-informed methods \cite{zhaosecond,zhaopazo,dang2025fzoo,zhang2025learning}. 
% MeZO \cite{malladi2023fine} first shows that LLMs can be fine-tuned with an inference-level memory budget via forward-only ZO gradient estimation. Subsequent studies primarily address the high variance and slow convergence of ZO optimization in high-dimensional LLMs \cite{zhang2024revisiting}. A first group of methods reduces the effective search space. Low-rank approaches, such as LOZO \cite{chenenhancing} and TeZO \cite{sun2025tezo}, exploit low-rank structures across parameter or temporal dimensions. Sparse-update methods further reduce dimensionality by fine-tuning sensitive parameters \cite{guozeroth}, magnitude-selected subsets \cite{liu2026sparse}, layer-wise sparse parameters \cite{wang2024simultaneous}, or tensorized adapters \cite{yang2024adazeta}. A second group improves the quality of ZO estimation and optimization dynamics, including variance-reduced updates \cite{gautam2024variance}, momentum-based perturbation and multi-query estimation \cite{jiang2024zo,peng2025muzo}, and curvature-aware or Hessian-informed methods \cite{zhaosecond,zhaopazo,dang2025fzoo,zhang2025learning}. 

\begin{figure*}[!t]
  \centering
  \includegraphics[width=0.975\textwidth]{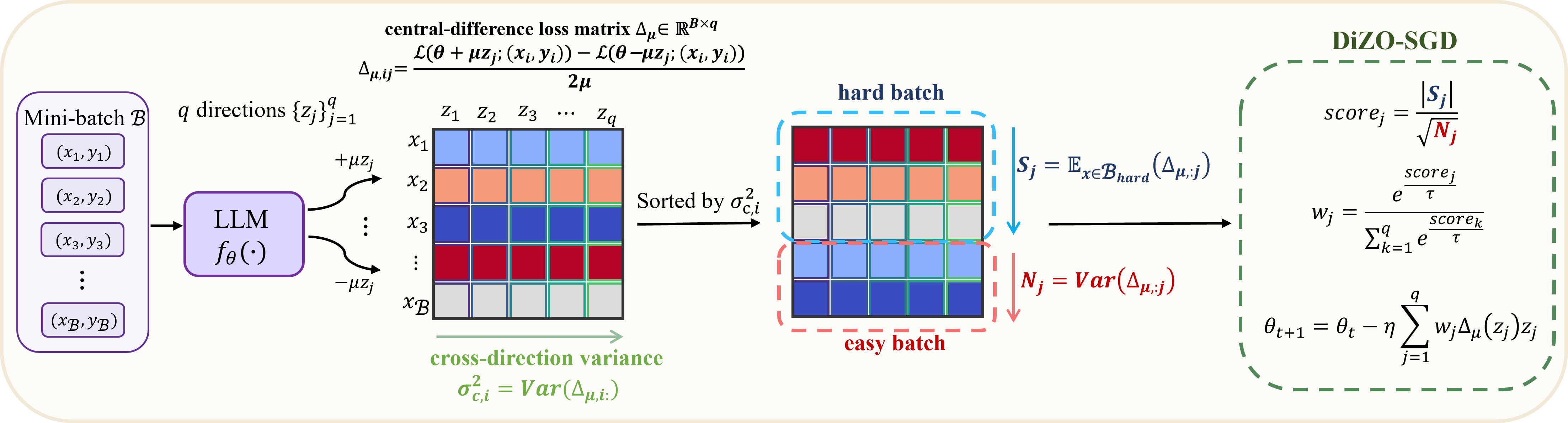}
  \caption{
  Overview of DiZO. On a batch $\mathcal{B}$ of size $B$, DiZO first computes a per-sample finite-difference matrix $\boldsymbol{\Delta}_{\mu}\in \mathbb{R}^{B\times q}$ on $q$ query perturbations, then partitions samples into hard and easy subsets and computes direction-wise SNR scores, and reweights perturbation directions based on these scores. The green arrow (\textcolor{green!45!black}{\(\rightarrow\)}) denotes the cross-direction variance of each sample (calculated along each row), while the blue (\textcolor{cyan!90!blue}{\(\downarrow\)}) and red (\textcolor{red!60}{\(\downarrow\)}) arrows denote the across-sample mean or variance in each direction (calculated along each column).
  }
  \label{fig:DiZO}
\end{figure*}

\section{Preliminary on ZO Optimization}
ZO optimization estimates gradients through multiple perturbations
without backpropagation. According to the choice of perturbation,
ZO methods can be categorized into coordinate-wise gradient estimation
(CGE) and randomized vector-wise gradient estimation
(RGE) \citep{Spall_SA}. In each forward pass, CGE perturbs only one parameter coordinate, while RGE estimates the gradient by perturbing parameters along random directions. 

Generally, the central finite-difference can be expressed as
\begin{equation}
\label{eq:central-diff}
\Delta_{\mu}(z)= \frac{\mathcal{L}(\theta+\mu z;\mathcal{B}) 
- \mathcal{L}(\theta-\mu z;\mathcal{B})}{2\mu},
\end{equation}
where $\mathcal{L}(\theta;\mathcal{B})$ denotes the loss over a mini-batch \(\mathcal{B}\!=\!\{(x_i,y_i)\}_{i=1}^{B}\),
$\theta \in \mathbb{R}^{d}$ denotes the model parameters to be updated,
$\mu$ is a small perturbation scale, and $z \in \mathbb{R}^{d}$ is the perturbation. 

Then, RGE can be expressed as \cite{nesterov2017random,duchi2015optimal}
\begin{equation}
\label{eq:RGE}
\hat{\nabla}_{\theta} \mathcal{L}(\theta;\mathcal{B})= \frac{1}{q}\sum_{j=1}^{q} \Delta_{\mu}(z_j)z_j,
\end{equation}
which typically uses a perturbation from a Gaussian
distribution $z_j \sim \mathcal{N}(0,I_d)$ or a Rademacher
distribution \citep{Spall_AS}. $q$ is the query number.
RGE averages over $q$ random directions with $q \ll d$.
With the RGE gradient estimation $\hat{\nabla}_{\theta}\mathcal{L}(\theta_t;\mathcal{B})$, the parameters can be updated via SGD with a learning rate $\eta$ as
\begin{equation}
\label{eq:SGD}
\theta_{t+1}=\theta_{t}-\eta\hat{\nabla}_{\theta}\mathcal{L}(\theta_t;\mathcal{B}).
\end{equation}

\section{Method}

While it has been shown that using multiple queries can improve the performance over a single query \cite{zhang2024revisiting,peng2025muzo}, these methods treat perturbation directions uniformly and ignore the fact that not all perturbation directions are equally reliable. This motivates us to exploit the per-sample finite-difference matrix generated by multiple queries to identify more reliable perturbation directions to improve ZO fine-tuning.

To this end, we propose DiZO, which reweights multiple perturbation directions using SNR scores computed from finite differences. 
First, denote the finite-difference matrix  computed by $q$ queries by
\begin{equation}
\label{eq:diff-matrix}
\boldsymbol{\Delta}_{\mu}=[\Delta_{\mu,ij}]\in\mathbb{R}^{B\times q},
\end{equation}
where $B\!=\!|\mathcal{B}|$ is the batch-size.
For a sufficiently small $\mu$, the per-sample and per-direction central difference \(\Delta_{\mu,ij}\) can be expressed as
\label{eq:Persample_central-diff}
\begin{align}\notag
\Delta_{\mu,ij}&=\frac{\mathcal{L}(\theta\!+\!\mu z_j;(x_i,y_i))\!-\!\mathcal{L}(\theta\!-\!\mu z_j; (x_i,y_i))}{2\mu}\\\notag
&\approx\nabla_{\theta}\mathcal{L}(\theta; (x_i,y_i))^\top z_j=g_{x_i}^{\top}z_j,
\end{align}
which approximates the directional derivative of the loss along $z_j$.
To mitigate the variance of ZO gradient estimates, we employ Rademacher perturbations, $z_j\sim\{-1,+1\}^d$ \citep{ma2025revisiting}.

In the following subsections, we show that $\boldsymbol{\Delta}_{\mu}$ provides two complementary views of the optimization process:

\begin{enumerate}[
    label=\arabic*),
    leftmargin=*,
    topsep=3pt,
    itemsep=3pt,
    parsep=0pt,
    partopsep=0pt
]
    \item For a fixed perturbation direction, the variance across
    samples reflects the heterogeneity of the projected gradients,
    which indicates \textit{how consistently the direction behaves across
    different examples}.

    \item For a fixed sample, the variance across perturbation
    directions approximates its gradient norm, which provides
    \textit{a ZO proxy for sample difficulty}.
\end{enumerate}

These observations suggest that the same ZO queries used for gradient estimation can also be used to estimate the reliability of perturbation directions.
% Based on this, we propose DiZO, which reweights directions based on direction-wise SNR scores computed from $\boldsymbol{\Delta}_{\mu}$. 

\subsection{Projected Gradient Heterogeneity}

\citet{yin2018gradient} introduce gradient diversity to characterize
dissimilarity among concurrently computed per-example gradients and show
that it induces a data-dependent bound on the effective batch-size for
scalable mini-batch SGD. Complementarily, \citet{mccandlish2018empirical}
formalize the gradient noise scale (GNS), a scalar signal-to-noise measure derived from the covariance of per-example gradients, and show that it predicts the critical batch-size in large-batch training. Moreover, \citet{Gray_layergnoise} demonstrate that per-example gradient norms enable low-variance GNS estimation.

Motivated by this connection between sample-wise gradient variation and optimization efficiency, we study a direction-wise notion of sample heterogeneity in ZO optimization. 
For perturbation direction $z_j$, the cross-sample variance satisfies
\begin{equation}
\label{eq:cross_col_var}
\begin{aligned}
\sigma_{x,j}^{2}
:= \operatorname{Var}_{x\in\mathcal{B}}(\Delta_{\mu,:j}) \approx \operatorname{Var}_{x\in\mathcal{B}}(g_{x}^\top z_j) = z_j^\top \boldsymbol{\Sigma}_{x} z_j,
\end{aligned}
\end{equation}
where 
$\boldsymbol{\Sigma}_x \!:=\! \mathbb{E}_{x}[(g_x\!-\!\bar{g})(g_x\!-\!\bar{g})^\top]$ is the cross-sample covariance of first-order gradient with
$g_x \!:=\! \nabla_\theta\mathcal{L}(\theta;(x,y))$ and
$\bar{g} := \mathbb{E}_{x}[g_x]$.

Thus, $\sigma_{x,j}^{2}$ measures the variance of per-sample gradients after projection onto
$z_j$, equivalently the quadratic form $z_j^T\boldsymbol{\Sigma}_{x}z_j$ of the cross-sample gradient covariance matrix along direction $z_j$.
It quantifies the degree of sample-wise disagreement observed along this perturbation direction. 
Our method estimates this projected heterogeneity, and utilizes it as a reliability signal for direction reweighting.

% \begin{figure}[!t]
%   \centering
%   \includegraphics[width=0.975\columnwidth]{Figures/direction_projected_covariance_by_easy_ratio_raw_replot.pdf}
%   \caption{Sample gradient heterogeneity $N_j$ under different proportions $\beta$ of $\mathcal{B}_{easy}$. We compared the true projections of the covariance of the BP gradients for each sample across 100 perturbation directions with the estimated cross-sample standard deviations for each direction across different subsets. After sorting the results by the magnitude of the true projections, we obtained the results shown in the figure.}
%   \label{fig:Nj}
% \end{figure}

\begin{figure}[!t]
  \centering
  \includegraphics[width=0.75\columnwidth]{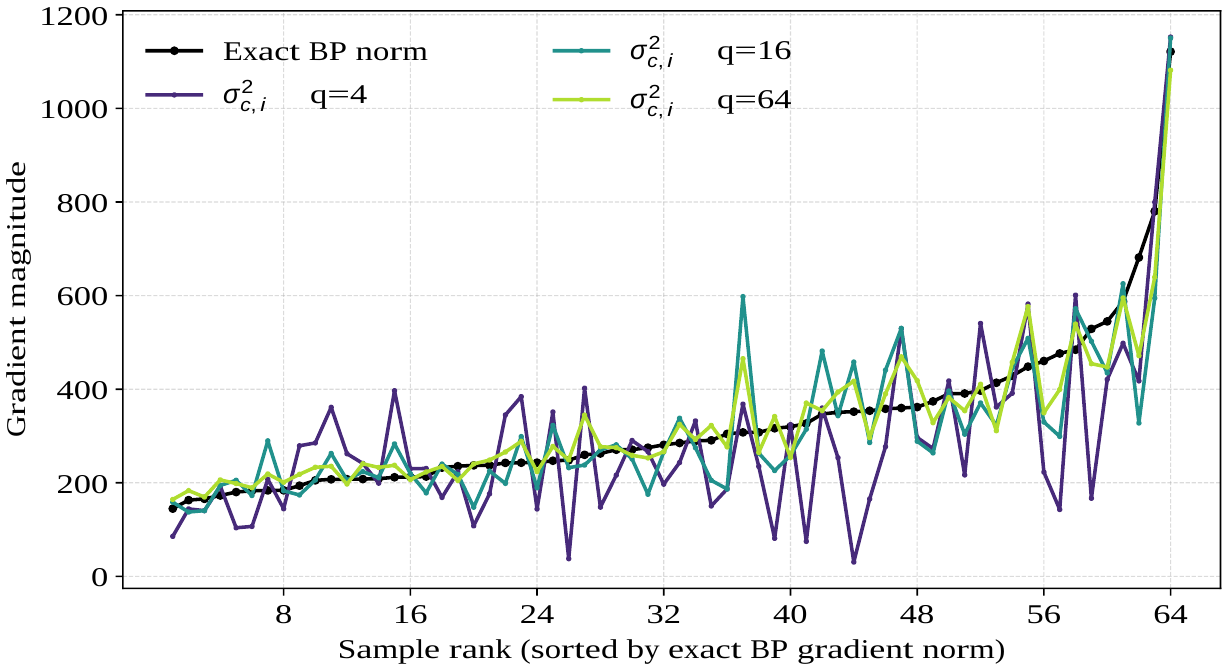}
  \caption{Sample gradient norm $\|\nabla_\theta\mathcal{L}(\theta_t;x_i)\|^2$ and its proxy $\sigma_{c,i}^2$ estimated with different $q$ (uisng 64 SST-2 samples with OPT-1.3B). 
  %Samples are sorted by $\|\nabla_\theta\mathcal{L}(\theta_t;x_i)\|^2$.
  }
  \label{fig:std}
\end{figure}

\begin{figure}[!t]
  \centering

  \includegraphics[width=0.975\columnwidth]
  {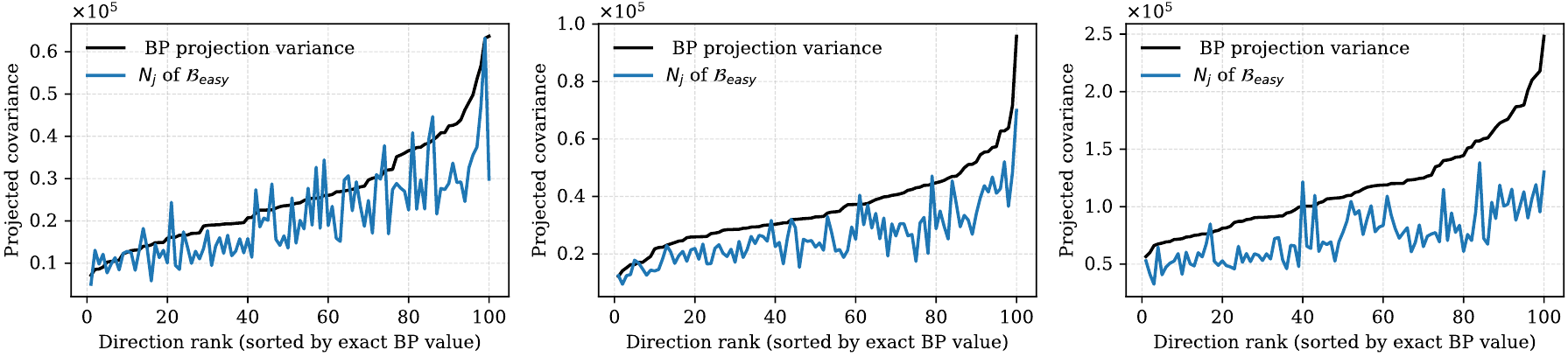}

  \vspace{-1mm}

  \parbox{0.975\columnwidth}{%
    \makebox[0.32\linewidth][c]{\small (a) $\beta=0.2$}\hfill
    \makebox[0.32\linewidth][c]{\small (b) $\beta=0.4$}\hfill
    \makebox[0.32\linewidth][c]{\small (c) $\beta=1.0$}
  }

  \vspace{-1mm}

  \caption{Comparison of $N_j\!=\!\operatorname{Var}_{x\in\mathcal{B}_{\mathrm{easy}}}
    (\boldsymbol{\Delta}_{\mu,:j})$ and $z_j^\top\Sigma_x^{easy}z_j$ on SST-2 with OPT-1.3B for different $\mathcal{B}_{easy}$ ratios 
    % (a) $\beta=0.25$, (b) $\beta=0.5$, and (c) $\beta=1.0$
    over 100 directions sorted by $z_j^\top\Sigma_x^{easy}z_j$.}
  \label{fig:Nj}
\end{figure}

\subsection{Easy-Hard Example Selection}

However, high projected heterogeneity is not necessarily detrimental. It may also arise from difficult or informative samples whose gradients deviate from the majority. Directly down-weighting directions with large  $\sigma_{x,j}^2$ may therefore suppress useful learning signals from hard samples and hurt generalization. To decouple informative difficulty from noisy directional inconsistency, we further introduce a sample-wise gradient-norm proxy based on cross-direction variance. Prior work has shown that the cross-direction variance over a mini-batch can serve as a proxy for $\|\nabla_\theta \mathcal{L}\theta_t;\mathcal{B})\|^2$ \cite{dang2025fzoo}. 
A sample-wised proxy of $\|\nabla_{\theta}\mathcal{L}(\theta_t;x)\|^2$ is given by
\begin{align}\notag
\label{eq:cross_row_var}
\sigma_{c,i}^{2}:&=\operatorname{Var}_{z}(\Delta_{\mu,i:})\approx\operatorname{Var}_{z}(g_x^\top z)\\\notag
&=\mathbb{E}_z\big(g_x^\top z-\mathbb{E}_z(g_x^\top z)\big)^2=g_x^\top\mathbb{E}_z\big(zz^\top\big)g_x\\
&=\|\nabla_{\theta}\mathcal{L}(\theta_t;x_i)\|^2.
\end{align}
This proxy is closely related to GraNd, which ranks training samples by the expected norm of their per-example loss gradients~\citep{Paul_Diet}. 
Figure ~\ref{fig:std} shows that $\sigma_{c,i}^{2}$ can approximates per-sample gradient-norm. Increasing $q$ can reduces estimation variance but would incur greater query cost, we therefore use $q=4$ to balance accuracy and efficiency.

% \textcolor{red}{Figure ~\ref{fig:std} reports per-sample gradient-norm estimates obtained with different numbers of perturbation directions (q), using OPT-1.3B on 64 SST-2 examples. Increasing (q) reduces estimation variance and error but incurs greater query cost; we therefore adopt (q=4) to balance accuracy and efficiency.}

\subsection{Decoupled Direction Reweighting}

As illustrated in Figure \ref{fig:DiZO}, DiZO first estimates per-sample difficulty through cross-direction variance $\sigma_{c,i}^{2}$ and and selects hard and easy subsets with separate ratios. Then, it estimates the descent signal of each perturbation direction using hard examples, which are more likely to contain informative task-adaptation signals. In contrast, directional inconsistency is estimated using $\sigma_{x,j}^{2}$ computed on easy examples, whose gradients are typically more stable for measuring the consistency. Combining these two quantities yields a direction-wise SNR score, which is used to reweight randomized directions.
The pseudocode is provided in \hyperref[app:pseudocode]{\mbox{Appendix~\ref*{app:pseudocode}}}. 
% DiZO uses these scores to reweight randomized directions, which assigns larger weights to directions that exhibit strong learning signals while remaining consistent on easy examples.

Specifically, we use $\sigma_{c,i}^{2}$ to partition each mini-batch into hard and easy subsets:
the top-$\alpha$ fraction forms $\mathcal{B}_{\mathrm{hard}}$, and the
bottom-$\beta$ fraction forms $\mathcal{B}_{\mathrm{easy}}$.
For each perturbation direction $z_j$, we estimate its learning signal using
the mean finite difference over hard samples
\begin{equation}
\label{eq:descent_signal}
\begin{aligned}
S_j
&:= \mathbb{E}_{x\in\mathcal{B}_{\mathrm{hard}}}
    [\boldsymbol{\Delta}_{\mu,xj}] \approx
\left(
\mathbb{E}_{x\in\mathcal{B}_{\mathrm{hard}}}[g_x]
\right)^\top z_j .
\end{aligned}
\end{equation}
This signal emphasizes directions that are informative for difficult samples.
Meanwhile, we estimate directional inconsistency using only easy samples
\begin{equation}
\label{eq:noise_signal}
\begin{aligned}
N_j= \operatorname{Var}_{x\in\mathcal{B}_{\mathrm{easy}}}
    (\boldsymbol{\Delta}_{\mu,:j})=z_j^\top \boldsymbol{\Sigma}_x^{\mathrm{easy}} z_j .
\end{aligned}
\end{equation}

\begin{figure}[!t]
  \centering
  \includegraphics[width=0.75\columnwidth]{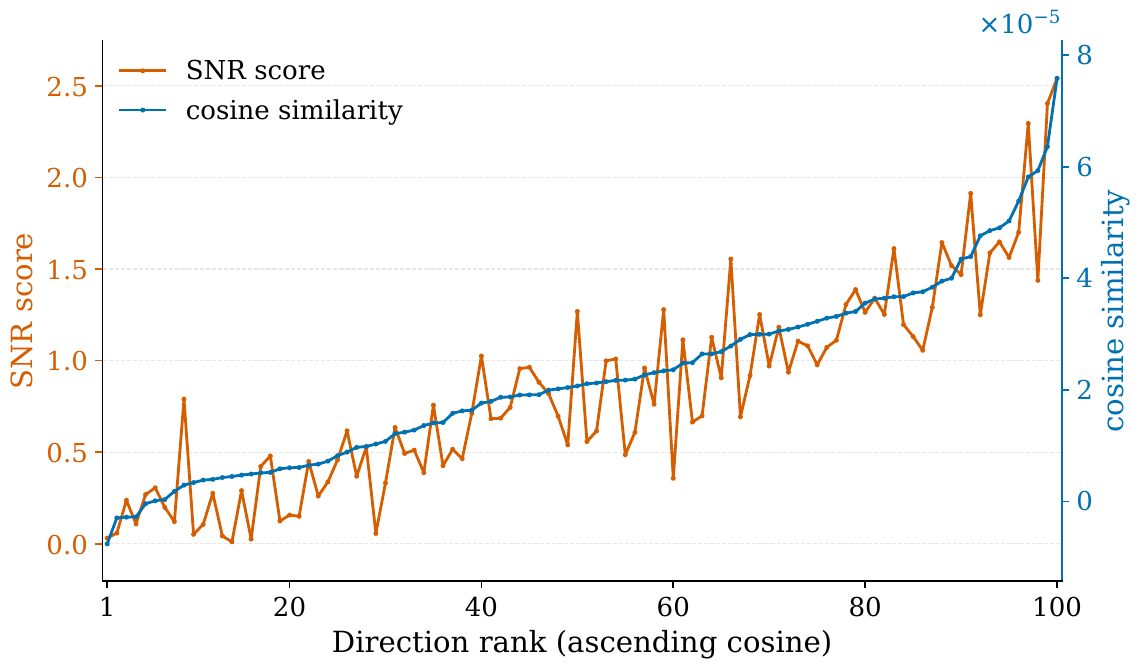}
  \caption{Relationship between the SNR score \eqref{eq:snr} and $\operatorname{cos}(\hat{g}_j,\nabla\mathcal{L}(\theta;\mathcal{B}))$. Directions are ranked by $\operatorname{cos}(\hat{g}_j,\nabla\mathcal{L}(\theta;\mathcal{B}))$.}
  \label{fig:SNR_cos}
\end{figure}

Then, we compute a direction-wise SNR as
\begin{equation}
\label{eq:snr}
\begin{aligned}
S\!N\!R_j=\frac{|S_j|}{\sqrt{N_j+\epsilon}}.
\end{aligned}
\end{equation}
We normalize the scores across the $q$ perturbation directions
with a softmax
\begin{equation}
\label{eq:snr_score}
\begin{aligned}
w_j=\frac{
\exp\left(S\!N\!R_j / \tau\right)
}{
\sum_{k=1}^{q}
\exp\left(S\!N\!R_k/\tau\right)
},
\end{aligned}
\end{equation}
where $\tau$ controls the effective diversity of the directional weights. A smaller $\tau$ concentrates the weights on a few high-scoring directions, whereas a larger $\tau$ yields a more uniform distribution and preserves greater directional diversity.

Using $w_j$ as the direction weight, we reweight the $q$-query RGE in \eqref{eq:RGE} as
\begin{equation}
\label{eq:reweight_grad}
\begin{aligned}
\hat{g}(\theta_t;\mathcal{B})
=\sum_{j=1}^{q}w_j \Delta_{\mu}(z_j) z_j.
\end{aligned}
\end{equation}

DiZO estimates signal strength from hard examples and directional inconsistency from easy examples. To validate the latter design, we rank 64 SST-2 examples by their exact per-example BP gradient norm with OPT-1.3B and construct easy subsets $\mathcal{B}_{easy}$ with varying ratio $\beta$. For each of 100 perturbation directions, we compare the cross-example variance of finite differences with the corresponding directional projection of the exact gradient covariance. As shown in Figure~\ref{fig:Nj}, the gap widens as $\beta$ increases and harder examples enter the subset, which indicates that hard examples introduce substantial directional heterogeneity that should not be treated as pure noise.

We further examine whether the resulting SNR score captures perturbation-direction quality. For each mini-batch, we construct hard and easy subsets with $\alpha=0.75$ and $\beta=0.5$, respectively, and evaluate 100 perturbation directions. For each direction, we compute its SNR score and its ZO-BP alignment,
$\cos\!\left(\hat{g}_j,\nabla_\theta\mathcal{L}(\theta;\mathcal{B})\right)$,
where $\hat{g}_j=\Delta_\mu(z_j)z_j$. 
As shown in Figure~\ref{fig:SNR_cos}, after averaging both quantities across mini-batches, the SNR score generally increases with ZO-BP alignment, which shows that the SNR score \eqref{eq:snr} can well reflect the direction quality. Additional SNR experiments are provided in \hyperref[app:snr]{\mbox{Appendix~\ref*{app:snr}}}.
% SNR tends to rank better-aligned directions more highly.

\textcolor{red}{
% This separation is essential because cross-example variance conflates estimation noise with informative gradient disagreement from hard examples. By estimating signal strength from hard examples and directional stability from easy examples, DiZO preserves informative heterogeneity while downweighting unreliable directions. 
% For more SNR-related experiments, please refer to the supplementary materials.
}

% \subsection{Heuristic Adaptive Learning Rate}
% DiZO updates parameters with the SGD method,
% \begin{equation}
% \begin{aligned}
% \theta_{t+1}&=\theta_t-\eta\hat{g}(\theta_t;\mathcal{B})\\
% &=\theta_t-\eta\sum_{j=1}^{q}w_j \Delta_{\mu}(z_j) z_j\\
% &=\theta_t-\sum_{j=1}^{q}\underbrace{\eta w_j}_{\eta_j}\Delta_{\mu}(z_j) z_j.
% \end{aligned}
% \end{equation}
% DiZO assigns a weight to each direction, which is equivalent to reallocating the learning rate $\eta_j=\eta w_j$ for each direction based on heuristic information. Each perturbation direction induces a candidate parameter update. Rather than uniformly averaging these updates, DiZO allocates direction-specific effective step sizes according to a signal-to-heterogeneity score. The numerator measures the net directional response on hard examples, while the denominator quantifies the cross-example disagreement among easy examples. Consequently, directions that exhibit strong hard-example signals and consistent easy-example responses receive larger effective step sizes, whereas weak or sample-sensitive directions are suppressed.

\section{Convergence Analysis}
% To derive the convergence of DiZO, 
We first introduce several standard assumptions widely used for nonconvex convergence analysis of neural networks:
\begin{assumption}[\textbf{L-smoothness}]
\label{ass:l-smooth}
Assume the loss function $\mathcal{L}(x; \theta)$ is L-smooth respect to parameter $\theta$. Denote the global objective by $\mathcal{L}(\theta)=\mathbb{E}_{x}[\mathcal{L}(x;\theta)]$. For any $\theta,\theta^\prime \in \mathbb{R}^d$,
\begin{equation}
    \begin{aligned}
        \|\nabla\mathcal{L}(\theta)-\nabla\mathcal{L}(\theta^\prime)\| \leq L\|\theta-\theta^\prime\|.
    \end{aligned}
\end{equation}
\end{assumption}

% \paragraph{Assumption 1 (L-smooth): }
% Assume the loss function $\mathcal{L}(x; \theta)$ is L-smooth respect to parameter $\theta$. Denote the global objective by $\mathcal{L}(\theta)=\mathbb{E}_{x}[\mathcal{L}(x;\theta)]$. For any $\theta,\theta^\prime \in \mathbb{R}^d$,
% \begin{equation}
%     \begin{aligned}
%         \|\nabla\mathcal{L}(\theta)-\nabla\mathcal{L}(\theta^\prime)\| \leq L\|\theta-\theta^\prime\|
%     \end{aligned}
% \end{equation}
\begin{assumption}[\textbf{Bounded-variance}]
\label{ass:var}
The mini-batch first-order gradient has bounded variance
\begin{equation}
\begin{aligned}
   \mathbb{E}\|\nabla\mathcal{L}(\theta;\mathcal{B})\|^2\leq \|\nabla\mathcal{L}(\theta)\|^2+\xi^2,
\end{aligned}
\end{equation}
where $\xi^2$ is a constant.    
\end{assumption}
% \paragraph{Assumption 2 (Bounded-variance): }
% The mini-batch back propagation gradient has bounded variance: 
% \begin{equation}
% \begin{aligned}
%    \mathbb{E}\|\nabla\mathcal{L}(\theta;\mathcal{B})\|^2\leq \|\nabla\mathcal{L}(\theta)\|^2+\xi^2,
% \end{aligned}
% \end{equation}
% where $\xi^2$ is a constant.
\begin{assumption}[\textbf{Bounded-SNR}]
\label{ass:SNR}
Assume that the SNR score \eqref{eq:snr} for each direction satisfies
\begin{equation}\label{eq:boundedSNR}
    \begin{aligned}
        \max SNR_j-\min SNR_j\leq R.
    \end{aligned}
\end{equation}

With \eqref{eq:boundedSNR}, the normalized weight \eqref{eq:snr_score} has upper and lower bounds: $ \underline{w}\leq w_j\leq\overline{w}$, where $ \underline{w}=\frac{1}{1+(q-1)e^{\frac{R}{\tau}}}$ and $\overline{w}=\frac{e^{\frac{R}{\tau}}}{e^{\frac{R}{\tau}}+(q-1)}$. Then, we have the following results.
\end{assumption}
% \paragraph{Assumption 3 (Bounded-SNR): }
% Assume that the SNR score \eqref{eq:snr} for each direction satisfies:
% \begin{equation}
%     \begin{aligned}
%         \max SNR_j-\min SNR_j\leq R.
%     \end{aligned}
% \end{equation}
% Then, the normalized weight \eqref{eq:snr_score} has upper and lower bounds: $ \underline{w}\leq w_j\leq\overline{w}$, where $ \underline{w}=\frac{1}{1+(q-1)e^{\frac{R}{\tau}}}$ and $\overline{w}=\frac{e^{\frac{R}{\tau}}}{e^{\frac{R}{\tau}}+(q-1)}$.
% \begin{equation}
%     \begin{aligned}
%        \underline{w}=\frac{1}{1+(q-1)e^{\frac{R}{\tau}}}, \overline{w}=\frac{e^{\frac{R}{\tau}}}{1+(q-1)e^{\frac{R}{\tau}}}
%     \end{aligned}
% \end{equation}
% \paragraph{Lemma 1 (Estimation error of DiZO): }
% For a given $\mathcal{L}(\theta)=\mathbb{E}_{x}[\mathcal{L}(x;\theta)]$, the error between the gradient estimated by DiZO and the global gradient satisfies:
\begin{lemma}
\label{lemm:1}
Under Assumptions ~\ref{ass:l-smooth}-\ref{ass:SNR}, the iteration of DiZO satisfies:
\begin{equation}
\begin{aligned}
\label{eq:first order}
\mathbb{E}[\nabla\mathcal{L}(\theta_{t})^\top \hat{g}_t]
&\geq\underline{w}q\|\nabla\mathcal{L}(\theta_t)\|^2-\frac{(\overline{w}-\underline{w})q\xi^2}{4}\\
&\quad-\frac{\mu L d^\frac{3}{2}}{2}\|\nabla\mathcal{L}(\theta_{t})\|,\\
\end{aligned}
\end{equation}
\begin{equation}
    \begin{aligned}
    \label{eq:second order}
\mathbb{E}[\|\hat{g}_t\|^2]
&\leq2\overline{w}qd(\|\nabla\mathcal{L}(\theta_t)\|^2+\xi^2)+\frac{\mu^2L^2d^3}{2}.
    \end{aligned}
\end{equation}
\end{lemma}
% \paragraph{Lemma 1: }
% Under Assumptions ~\ref{ass:l-smooth}-~\ref{ass:SNR}, the iteration of DiZO satisfies:
% \begin{equation}
% \begin{aligned}
% \label{eq:first order}
% \mathbb{E}[\nabla\mathcal{L}(\theta_{t})^\top \hat{g}_t]
% &\geq\underline{w}q\|\nabla\mathcal{L}(\theta_t)\|^2-\frac{(\overline{w}-\underline{w})q\xi^2}{4}\\
% &\quad+\frac{\mu L d^\frac{3}{2}}{2}\|\nabla\mathcal{L}(\theta_{t})\|,\\
% \end{aligned}
% \end{equation}
% \begin{equation}
%     \begin{aligned}
%     \label{eq:second order}
% \mathbb{E}[\|\hat{g}_t\|^2]
% &\leq2\overline{w}qd(\|\nabla\mathcal{L}(\theta_t)\|^2+\xi^2)+\frac{\mu^2L^2d^3}{2}.
%     \end{aligned}
% \end{equation}

\begin{theorem}[\textbf{Convergence of DiZO}]
\label{thm:dizo-convergence}
Assume that A\ref{ass:l-smooth}-A\ref{ass:SNR} hold. With training time $T$ and learning rate $\eta=q\underline{w}/\Big({2Lq\overline{w}d+2\sqrt{(Lq\overline{w}d)^2+\frac{TM}{\mathcal{L}(\theta_0)-\mathcal{L}(\theta^\star)}}}\Big)$, then the iteration of DiZO satisfies:
% \begin{equation}
%     \begin{aligned}
%     \label{eq:convergence}
%         \frac{1}{T}\sum_0^T\mathbb{E}[\|\nabla\mathcal{L}(\theta_t)\|^2]
%         &\leq \frac{(\overline{w}-\underline{w})\xi^2}{2\underline{w}}+\frac{L^2d^3\mu^2}{4q^2\underline{w}^2}\\
%         &\quad+\frac{8}{q^2\underline{w}^2}\sqrt{\frac{(\mathcal{L}(\theta_0)-\mathcal{L}(\theta^\star))M}{T}}\\
%         &\quad+\frac{16L\overline{w}d(\mathcal{L}(\theta_0)-\mathcal{L}(\theta^\star))}{q\underline{w}^2T}
%     \end{aligned}
% \end{equation}
\begin{equation}
\begin{aligned}
\frac{1}{T}\!\sum_0^{T-1}\!\mathbb{E}[\|\nabla\mathcal{L}(\theta_t)\|^2]\!\leq\! O\Big(\!\frac{\sqrt{M}}{\underline{w}^2\sqrt{T}}\!\Big)\!+\!O\Big(\!\frac{\overline{w}\!-\!\underline{w}}{\underline{w}}\xi^2\!\Big)\!+\!O(\mu^2),        
\end{aligned}
\end{equation}
where $M=\big(2Lq^3\underline{w}\overline{w}(\overline{w}+\underline{w})d\xi^2+L^3\mu^2(q^2\underline{w}^2d^3+q\overline{w}d^4)\big)/16$.
\end{theorem}

\begin{figure}[t]
    \centering
    \includegraphics[width=0.975\columnwidth]{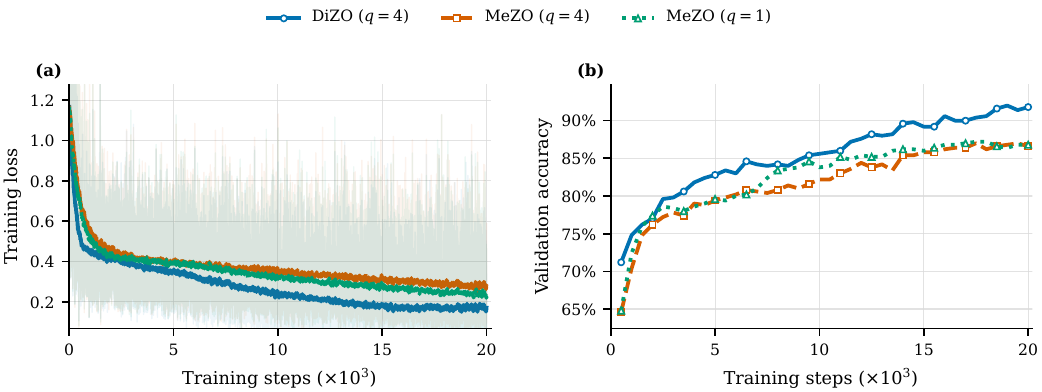}
    \caption{Loss curve and validation accuracy comparison between DiZO ($q\!=\!4$), MeZO ($q\!=\!4$) and MeZO ($q\!=\!1$) on SST-2 with Llama3-8B.}
    \label{fig:loss-acc}
\end{figure}

The proof is provided in \hyperref[app:proof]{\mbox{Appendix~\ref*{app:proof}}}.
% \paragraph{Discussion.}
From Theorem~\ref{thm:dizo-convergence}, when we choose $\eta=O(\frac{1}{\sqrt{T}})$, 
DiZO attains an $O(\frac{1}{\sqrt{T}})$ convergence rate toward a first-order stationary neighborhood. 
% The bound exposes a trade-off between directional adaptivity and weight concentration. For a fixed range of SNR scores, increasing the softmax temperature moves the weights toward uniformity, increasing $\underline{w}$ and decreasing $\overline{w}$. This reduces both the transient constants and the stationarity floor, tightening the worst-case guarantee at the cost of weaker directional adaptivity. Temperature therefore affects the constants and limiting neighborhood, but not the $\mathcal{O}(T^{-1/2})$ transient rate.
% As shown in Figure~\ref{fig:loss-acc}, the proposed direction reweighting method can significantly accelerate the convergence.
Figure~\ref{fig:loss-acc} shows a typical convergence curve of DiZO in comparison with MeZO and MeZO $(q=4)$.
Moreover, a detailed empirical analysis on the single-step descending property of DiZO that demonstrates the advantage of the proposed reweighting method is provided in \hyperref[app:descent]{\mbox{Appendix~\ref*{app:descent}}}. 

% A detailed empirical comparison on the single-step descending property of DiZO with and without using the proposed reweighting method is provided in the supplementary material. 

% \begin{table}[t]
% \centering

% % Restrict size and spacing changes to the tabular body
% \begingroup
% \small
% \setlength{\tabcolsep}{2pt}
% \renewcommand{\arraystretch}{0.7}
% \begin{tabular}{@{}lccccccc@{}}
% \toprule
% \textbf{Task}
% & \textbf{SST-2}
% & \textbf{SST-5}
% & \textbf{SNLI}
% & \textbf{MNLI}
% & \textbf{RTE}
% & \textbf{TREC}
% & \textbf{Avg.} \\
% \midrule
% Zero-shot
% & 79.0 & 35.5 & 50.2 & 48.8 & 51.4 & 32.0 & 49.5 \\
% LP
% & 91.3 & 51.7 & 80.9 & 71.5 & 73.1 & 89.4 & 76.3 \\
% \midrule
% MeZO
% & 93.3 & 53.2 & 83.0 & 78.3 & 78.6 & 94.3 & 80.1 \\
% HiZOO$^\dagger$
% & \textbf{95.5} & 53.2 & 82.6 & 77.7 & 80.0 & 94.6 & 80.6 \\
% FZOO
% & 94.2 & 55.1 & 84.6 & 79.9 & 79.1 & 95.6 & 81.4 \\
% LOZO
% & 94.1 & 53.0 & \textbf{85.4} & \textbf{80.4}
% & 79.7 & 95.5 & 81.4 \\
% DiZO
% & 94.8 & \textbf{55.4} & 84.4 & 79.3
% & \textbf{80.5} & \textbf{96.4} & \textbf{81.8} \\
% \bottomrule
% \end{tabular}

% \endgroup

% \caption{Results on RoBERTa-Large on six downstream tasks $(k=512)$.
% Results are averaged over five independent runs.
% Best results are in \textbf{bold}. HiZOO$^\dagger$ requires
% $2\times M$ memory.}
% \label{tab:K=512}
% \end{table}
\begin{table}[t]
\centering
\small
\setlength{\tabcolsep}{2pt}
\begin{tabular}{lccccccc}
\toprule
\textbf{Task}
& \textbf{SST-2}
& \textbf{SST-5}
& \textbf{SNLI}
& \textbf{MNLI}
& \textbf{RTE}
& \textbf{TREC}
& \textbf{Avg.} \\
\midrule
Zero-shot
& 79.0 & 35.5 & 50.2 & 48.8 & 51.4 & 32.0 & 49.5 \\
LP
& 91.3 & 51.7 & 80.9 & 71.5 & 73.1 & 89.4 & 76.3 \\
\midrule
MeZO
& 93.3 & 53.2 & 83.0 & 78.3 & 78.6 & 94.3 & 80.1 \\
HiZOO$^\dagger$
& \textbf{95.5} & 53.2 & 82.6 & 77.7 & 80.0 & 94.6 & 80.6 \\
FZOO
& 94.2 & 55.1 & 84.6 & 79.9 & 79.1 & 95.6 & 81.4 \\
LOZO
& 94.1 & 53.0 & \textbf{85.4} & \textbf{80.4}
& 79.7 & 95.5 & 81.4 \\
DiZO
& 94.8 & \textbf{55.4} & 84.4 & 79.3
& \textbf{80.5} & \textbf{96.4} & \textbf{81.8} \\
\bottomrule
\end{tabular}
\caption{
Results on six downstream tasks using RoBERTa-Large $(k=512)$.
Results for DiZO are averaged over five independent runs.
Best results are highlighted in \textbf{bold}. HiZOO$^\dagger$ requires $2\times M$ memory.
}
\label{tab:K=512}
\end{table}

\begin{table*}[t]
\centering
\footnotesize
 % \small
\setlength{\tabcolsep}{4.5pt}
\renewcommand{\arraystretch}{1.05}
\begin{tabular}{lcccccccccc}
\toprule
\textbf{Method} & \textbf{SST-2} & \textbf{RTE} & \textbf{CB} & \textbf{BoolQ} & \textbf{WSC} & \textbf{WiC} & \textbf{MultiRC} & \textbf{Copa} & \textbf{ReCoRD} & \textbf{Average} \\
\midrule
Zero-shot & 53.5 & 53.0 & 39.3 & 45.7 & 43.3 & 51.5 & 45.4 & 75.0 & 70.5 & 53.0 \\
ICL       & 80.0 & 53.0 & 46.4 & 58.7 & 47.1 & 51.1 & 46.2 & 69.0 & 71.0 & 58.1 \\
\midrule
MeZO          & 88.5 & 66.1 & 67.8 & 63.4 & 57.6 & 60.6 & 56.3 & 76.0 & \textbf{72.3} & 67.6 \\
MeZO (LoRA)   & 88.5 & 59.9 & 60.7 & 63.0 & 54.8 & 58.2 & 58.9 & \textbf{77.0} & 70.6 & 65.7 \\
MeZO (prefix) & \textbf{91.3} & 62.5 & 67.9 & \textbf{64.1} & 51.2 & 54.2 & \textbf{57.2} & 75.0 & 71.0 & 66.0 \\
\midrule
MeZO ($q\!=\!4$)          & 88.3 & 62.1 & \textbf{78.6} & \textbf{68.8} & 62.5 & 61.1 & 58.4 & 75.0 & 70.4 & 69.5 \\
MeZO ($q\!=\!4$, LoRA)   & 88.8 & \textbf{68.2} & 71.4 & \textbf{67.0} & 63.5 & 55.0 & 58.3 & 72.0 & 71.6 & 68.4 \\
MeZO ($q\!=\!4$, prefix) & 88.8 & 57.0 & 67.6 & 63.0 & 58.7 & 55.2 & 52.0 & 71.0 & \textbf{71.9} & 65.0 \\
\midrule
HiZOO          & 88.5 & 64.3 & 67.9 & 61.4 & 62.5 & 62.2 & \textbf{59.3} & 73.0 & 71.9 & 67.9 \\
HiZOO (LoRA)   & 88.5 & 64.6 & 69.6 & 63.1 & 54.8 & \textbf{60.6} & 58.9 & 76.0 & \textbf{72.5} & 67.6 \\
HiZOO (prefix) & \textbf{91.3} & \textbf{63.2} & 67.9 & 63.6 & 57.7 & 53.8 & 54.5 & 75.0 & 70.9 & 66.4 \\
\midrule
PaZO          & 89.0 & \textbf{66.4} & 69.6 & 63.4 & 61.5 & \textbf{63.2} & 57.6 & 75.0 & 72.1 & 68.6 \\
PaZO (LoRA)   & 88.5 & 62.8 & 73.2 & 63.4 & 54.8 & 58.2 & 58.9 & \textbf{77.0} & 72.1 & 67.7 \\
PaZO (prefix) & \textbf{91.3} & 62.3 & 67.9 & 63.4 & 57.7 & 53.8 & \textbf{57.2} & 75.0 & 71.0 & 66.6 \\
\midrule
DiZO          & \textbf{92.0} & \textbf{66.4} & 76.8 & 65.0 & \textbf{65.4} & 62.8 & 59.2 & \textbf{78.0} & 71.5 & \textbf{70.8}  \\
DiZO (LoRA)   & \textbf{91.1} & 64.6 & \textbf{75.0} & 66.7 & \textbf{65.4} & 59.9 & \textbf{61.6} & 75.0 & 72.1 & \textbf{70.2}  \\
DiZO (prefix) & 87.1 & 60.0. & \textbf{69.6} & 62.8 & \textbf{65.4} & \textbf{58.0} & 56.5 & 75.0 & 70.8 & \textbf{67.2}  \\
\bottomrule
\end{tabular}
\caption{Results on OPT-1.3B using 1000 samples. We consider full fine-tuning, LoRA and prefix-tuning. The best results under the same fine-tuning setting are highlighted in \textbf{bold}.
% Results on OPT-1.3B using 1000 samples. We fine-tune OPT-1.3B on different downstream datasets and evaluate the performance, applying LoRA and prefix-tuning.The best results are highlighted in \textbf{bold} to facilitate the comparison.
}
\label{tab:opt-1.3b}
\end{table*}

\begin{table*}[t]
\centering
% \small
\footnotesize
% \scriptfont
\setlength{\tabcolsep}{4.5pt}
\renewcommand{\arraystretch}{1.05}
\begin{tabular}{llcccccccccc}
\toprule
 \textbf{Method} & \textbf{SST-2} & \textbf{RTE} & \textbf{CB} & \textbf{BoolQ}& \textbf{WSC} & \textbf{WIC} & \textbf{MultiRC} & \textbf{Copa} & \textbf{ReCoRD} & \textbf{Average} \\
\midrule
 MeZO    & 92.2 & 74.4 & 69.5 & 76.7 & 63.5 & 57.8 & 77.6 & 88.0 & \textbf{85.6} & 76.1 \\
 MeZO ($q\!=\!4$)   & 89.4 & \textbf{82.3} & \textbf{89.3} & 81.5 & 64.4 & 62.9 & \textbf{83.1} & 87.0 & 79.9 & 79.9 \\
 HiZOO-L & \textbf{94.3} & 75.1 & 69.6 & 77.1 & 63.5 & 57.7 & 77.9 & 89.0 & \textbf{85.6} & 76.6 \\
 FZOO    & \textbf{94.3} & 77.6 & 69.6 & \textbf{81.8} & 65.4 & 60.8 & 81.5 & 88.0 & 85.3 & 78.3 \\
 DiZO    & 92.4 & 79.1 & \textbf{89.3} & 81.3 & \textbf{70.2} & \textbf{65.2} & 81.4 & \textbf{90.0} & 81.1 & \textbf{81.1} \\
\bottomrule
\end{tabular}
\caption{Results on Llama3-8B on nine downstream tasks using 1000 samples. %The best results are highlighted in bold.
}
\label{tab:llama-8b}
\end{table*}
\section{Experiments}
We evaluate DiZO across a diverse set of tasks, including the SuperGLUE
benchmark~\citep{wang2019superglue} and additional downstream datasets. Our
experiments cover both major LLM architectures: RoBERTa-Large
(350M)~\citep{liu2019roberta} as a representative encoder-only model, and
OPT-1.3B~\citep{zhang2022opt} together with Llama3-8B~\citep{grattafiori2024llama}
as representative decoder-only Transformer models. 
Experiments are conducted on A100 GPUs with 80GB memory.
\subsection{Masked Language Model}
We first conduct experiments for RoBERTa-Large (350M) on a variety of tasks, including sentiment classification, multiple choice, and topic classification tasks. We sample $k$ examples per class and consider two conditions with $k = 16$ and $k\!=\!512$, respectively. We compare zero-shot evaluation, linear probing (LP)~\citep{he2022masked}, in-context learning (ICL)~\citep{brown2020language}, MeZO~\citep{malladi2023fine}, HiZOO~\citep{Zhao_HiZOO} LOZO~\citep{chenenhancing} and FZOO~\citep{dang2025fzoo}. 

The results for $k\!=\!512$ are presented in Table~\ref{tab:K=512} and the results for $k\!=\!16$ are provided in \hyperref[app:settings]{\mbox{Appendix~\ref*{app:settings}}}.
% Tables~\ref{tab:K=16} in supplementary materials.
\textbf{DiZO consistently matches the strongest existing ZO baselines across both $k$-shot settings.}
% \textbf{DiZO remains competitive with leading ZO baselines across both data regimes.}
At $k=16$, it achieves 71.8\% average accuracy, outperforming FZOO by 0.4 percentage points and leading on MNLI and TREC. 
At $k=512$, it reaches 81.8\%, matching FZOO and LOZO on average while leading on SST-5, RTE, and TREC.

\subsection{Generative Language Models}

We further evaluate DiZO on larger generative OPT and Llama models, including OPT-1.3B and Llama3-8B. We compare DiZO with strong baselines HiZOO, LOZO and PaZO \cite{zhaopazo} on SuperGLUE tasks. For each task, we randomly sample 1,000, 500, and 1,000 examples as the training, validation, and test sets, respectively. In addition to full fine-tuning, we also evaluate DiZO under parameter-efficient fine-tuning (PEFT) settings. The results are reported in Tables 2 and 3. 

\textbf{On OPT-1.3B, DiZO achieves the highest average accuracy. Under full fine-tuning and LoRA tuning, DiZO outperforms the strong baseline PaZO by 2.2\% and 2.5\%, respectively. On Llama 3-8B, DiZO reaches 81.1\% average accuracy, exceeding FZOO by 2.8\%, and obtains the best or tied-best results on four of nine tasks: CB, WSC, WiC, and COPA}. These results demonstrate the scalability of the proposed SNR-based direction reweighting to larger generative models and PEFT settings.

% In particular, DiZO brings substantial gains on CB, WSC, and WIC, which suggests that sample-heterogeneity-aware direction reweighting can produce more reliable ZO gradient estimates for generative language models under limited perturbation budgets.

% \textcolor{red}{
\textbf{The gains are not explained by additional queries alone.}
We compare DiZO with uniform-weighted multi-query MeZO ($q\!=\!4$) using the same perturbation budget and hyperparameters. 
% The results for MeZO with $q\!=\!4$ indeed outperform other baselines in most cases, indicating that increasing the number of queries can yield improvement. 
The results of MeZO with $q\!=\!4$ in Tables 2 and 3 show that increasing the number of queries can yield distinct improvement in terms of the average accuracy on the tasks.
However, DiZO significantly outperforms MeZO ($q\!=\!4$) in all experiments, e.g., OPT-1.3B: 70.9\% vs. 69.5\% (full-finetuning), 70.2\% vs. 68.4\% (LoRA), and 67.2\% vs. 65.4\% (prefix); Llama3-8B: 81.1\% vs. 79.9\%. \textbf{These results demonstrate that DiZO’s performance gain stems not only from the increase of query number but also from the proposed directional reweighting method.} Experiment settings are presented in \hyperref[app:settings]{\mbox{Appendix~\ref*{app:settings}}}.
% }

\subsection{Memory Overhead Comparison}
\begin{figure}[t]
  \centering
    \includegraphics[width=0.85\linewidth]{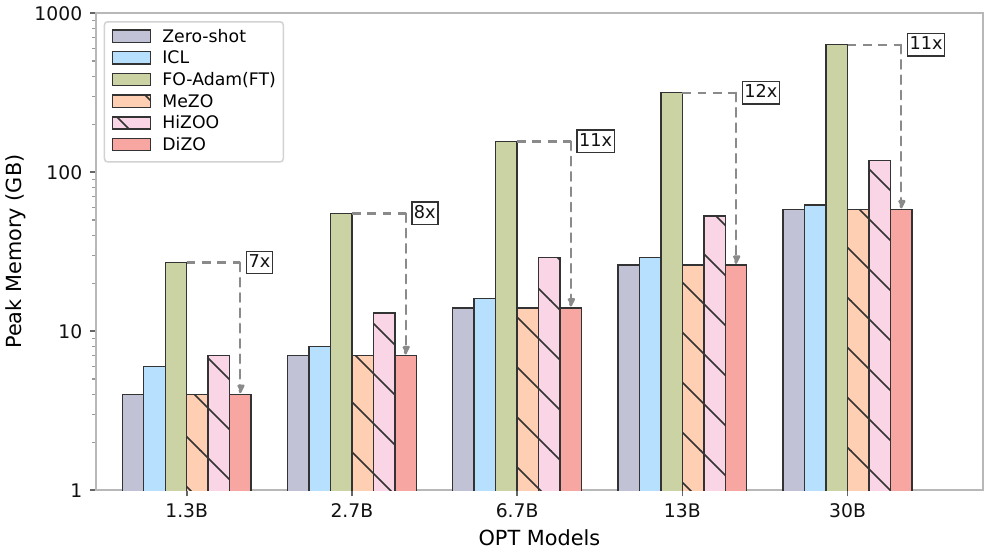}
    \caption{Comparison of GPU peak memory usage with different OPT models on the MultiRC task (400 tokens per example on average).}
    \label{fig:memory}
\end{figure}

Figure \ref{fig:memory} compares the GPU memory usage monitored by NVIDIA's nvidia-smi utility, conducted with a per-device batch size of 1. MeZO and DiZO have memory overhead comparable to that of the zero-shot baseline, substantially lower than that required by FO optimization methods. In contrast, HiZOO introduces additional memory consumption due to the need to store Hessian information. In addition, the memory overhead comparison of MeZO $(q=4)$, DiZO and FO on other tasks are provided in \hyperref[app:memory]{\mbox{Appendix~\ref*{app:memory}}}.

\begin{figure}[!t]
  \centering
  \includegraphics[width=0.75\columnwidth]{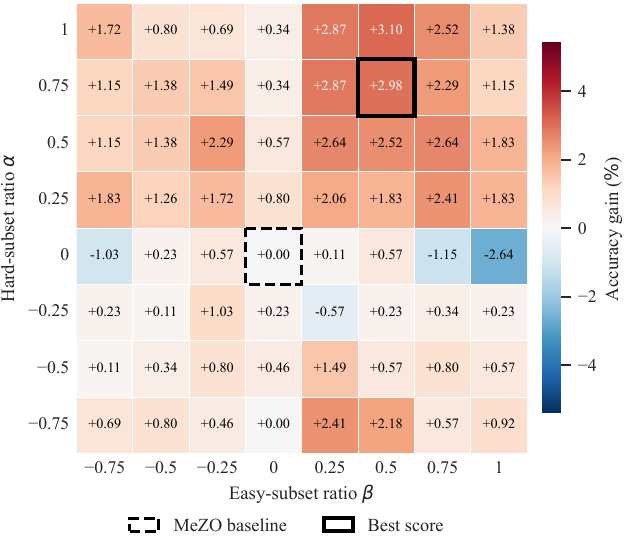}
  \caption{Test accuracy for different hard-subset ratio $\alpha$ and easy-subset ratio $\beta$. We subtracted the accuracy of MeZO ($q=4$) to highlight the difference.
  % after applying weighting based on the proportions of different $\mathcal{B}_{easy}     \&\mathcal{B}_{hard}$ ; we subtracted the accuracy of MeZO q=4 to highlight the differences.
  }
    \label{fig:ratio}
\end{figure}

% \begin{figure}[!t]
%   \centering
%   \includegraphics[width=0.975\columnwidth]{Figures/dizo_uniform_inner_product_difference_by_step_global.pdf}
%   \caption{A comparison of $\Delta_t^{global}$ for each step during training.}
%   \label{fig:differ_product}
% \end{figure}

\subsection{Computational Complexity}
Figure~\ref{fig:loss-acc} compares the loss curves of DiZO and MeZO on SST-2 with Llama 3-8B. DiZO achieves comparable accuracy in approximately half as many iterations as MeZO. 

Table~\ref{tab:wall-clock} compares the convergence step and the average runtime per iteration. Using two-sided finite difference, while MeZO and HiZOO only require $2$ or $3$ forward evaluations per update, DiZO and MeZO ($q\!=\!4$) require $2q$ forward evaluations per update, thus have larger per-step runtime. 
In addition, DiZO introduces only lightweight operations on the finite-difference matrix
$\Delta_\mu\in\mathbb{R}^{B\times q}$. Computing the sample- and direction-level statistics costs $\mathcal{O}(Bq)$ time, while sorting examples to construct the hard and easy subsets costs at most $\mathcal{O}(B\log B)$. The resulting overhead,
$\mathcal{O}(Bq+B\log B)$ time and $\mathcal{O}(Bq)$ memory, is negligible relative to language-model forward evaluations.
\subsection{Ablation Study}

% \paragraph{Effectiveness of the proposed direction reweighting.}
% To further illustrate the advantages of DiZO, we begin with the standard Decent Lemma to examine the relative magnitudes of the first-order decreases produced by DiZO and MeZO (q=4) during the training process. Figure~\ref{fig:differ_product} shows the relative magnitudes of the first-order descent quantities $\Delta_t^{global}=\nabla\mathcal{L}(\theta_t)^T(\hat{g}_t^{DiZO}-\hat{g}_t^{MeZO})$ for DiZO and MeZO (q=4). at nearly all time steps, the first-order decrease generated by DiZO  is greater than that produced by uniform weighting, further demonstrating DiZO’s convergence speed and the effectiveness of its weights.

\begin{table}[t]
\centering
\small
\setlength{\tabcolsep}{6pt}
\renewcommand{\arraystretch}{1.0}
\begin{tabular}{lccc}
\toprule
\textbf{Method}
& \textbf{convergence step}
& \textbf{per-step runtime}\\
\midrule
MeZO & 15500 & 81.41 ms \\
MeZO ($q=4$) & 19000 & 324.19 ms \\
HiZOO & 16500 & 145.11 ms \\
DiZO & 17000 & 324.37 ms \\
\bottomrule
\end{tabular}
\caption{Runtime comparison for full fine-tuning OPT-1.3B on SST-2. We report the average runtime per step and convergence step of each method.}
\label{tab:wall-clock}
\end{table}

\paragraph{Effectiveness of direction reweighting:}
To examine whether DiZO's improvement relies on correctly matching the computed weights to their corresponding directions, we compute DiZO weights for four directions using $\alpha=0.75$ and $\beta=0.5$, while altering only the assignment between weights and directions. \textit{Random} randomly permutes the weights across directions, whereas \textit{Reverse} assigns larger weights to directions with lower SNR. Both variants underperform DiZO, as shown in Table~\ref{tab:shuffling_weighting}. Reverse performs worst, falling below uniform MeZO ($q=4$) on all tasks.  The results show that DiZO benefits from correctly associating larger weights with more informative directions.

\begin{table}[t]
\centering
\small
\setlength{\tabcolsep}{6pt}
\renewcommand{\arraystretch}{1.0}

\begin{tabular}{lcccc}
\toprule
\textbf{Task}
& \textbf{DiZO}
& \textbf{Uniform}
& \textbf{Random}
& \textbf{Reverse} \\
\midrule
SST2 & 91.3 & 88.3 & 86.5 & 81.0\\
RTE  & 66.4 & 62.1 & 62.1 & 61.7\\
Copa & 78.0 & 75.0 & 76.0 & 73.0\\
\bottomrule
\end{tabular}
\caption{Test accuracy (\%) under different direction-weight assignments ($q=4$, $\alpha=0.75$, $\beta=0.5$). \textit{Uniform} uses equal weights, \textit{Random} permutes the DiZO weights, \textit{Reverse} pairs larger weights with
lower-SNR directions.}
\label{tab:shuffling_weighting}
\end{table}
\paragraph{Ablation on $\alpha$ and $\beta$:}
We study the sensitivity of DiZO to the $\mathcal{B}_{hard}$ and $\mathcal{B}_{easy}$ ratios. On SST-2 with OPT-1.3B, We sweep
$\alpha,\beta\in\{-0.75,-0.5,-0.25,0,0.25,0.5,0.75,1\},$
yielding 64 configurations. For $\alpha>0$, the numerator in \eqref{eq:snr} uses the hardest $\alpha$ fraction of examples, whereas $\alpha<0$ reverses the selection and uses the easiest $|\alpha|$ fraction. Similarly, $\beta>0$ computes the denominator in \eqref{eq:snr} from the easiest $\beta$ fraction, whereas $\beta<0$ uses the hardest $|\beta|$ fraction. Setting $\alpha=0$ or $\beta=0$ disables numerator- or denominator-based weighting, respectively, while $(\alpha,\beta)=(0,0)$ recovers MeZO ($q=4$).

Figure~\ref{fig:ratio} reports the accuracy change relative to this uniform baseline. Configurations with $\alpha>0$ and $\beta>0$ generally perform better, indicating that estimating signal strength from hard examples and directional inconsistency from easy examples is effective. In contrast, reversed or one-sided weighting yields smaller and less consistent gains, and can underperform uniform weighting. These results support the joint use of both components in DiZO. Additional results are presented in \hyperref[app:ablation]{\mbox{Appendix~\ref*{app:ablation}}}.

\section{Conclusion}
\label{sec:conclusion}

We presented DiZO, a direction reweighting method for memory-efficient ZO fine-tuning of LLMs. DiZO exploits the per-sample finite-difference matrix to estimate both sample difficulty and directional consistency, and constructs a direction-wise SNR score to reweight randomized directions in ZO gradient estimation. Experiments on various models show that DiZO improves fine-tuning performance over strong ZO baselines. These results suggest that sample-heterogeneity-aware direction reweighting is an effective strategy for improving ZO fine-tuning of LLMs.

\section*{Acknowledgments}
% This work was supported in part by the Brain Science and Brain-like Intelligence Technology—National Science and Technology Major Project under Grant 2022ZD0208700.
This work was supported in part by the Brain Science and Brain-like Intelligence Technology-National Science and Technology Major Project under Grant 2022ZD0208700, the National Natural Science Foundation of China (NSFC) under Grant 62676243, and  Shanghai Pilot Industry Innovation and Development Project (Artificial Intelligence Program) under Grant 2025-GZL-RGZN-01033.

% \bigskip
% \noindent Thank you for reading these instructions carefully. We look forward to receiving your electronic files!

\FloatBarrier
\bibliographystyle{aaai2027}
\bibliography{aaai2027}

\onecolumn
\raggedbottom
\appendix
\setcounter{secnumdepth}{2}
\numberwithin{equation}{section}
% Repeat the main-text theorem numbering in the proofs, with distinct PDF destinations.
\setcounter{assumption}{0}
\setcounter{lemma}{0}
\setcounter{theorem}{0}
\def\theHassumption{supp.\arabic{assumption}}
\def\theHlemma{supp.\arabic{lemma}}
\def\theHtheorem{supp.\arabic{theorem}}

\pdfbookmark[0]{Supplementary Material}{supplementary}
\section*{Supplementary Material}

\section{Proof of Lemma 1 and Theorem 1}
\label{app:proof}
% To derive the convergence of DiZO, 
We first introduce several standard assumptions widely used for nonconvex convergence analysis of neural networks:
\begin{assumption}[\textbf{L-smoothness}]
\label{supp:ass:l-smooth}
Assume the loss function $\mathcal{L}(x; \theta)$ is L-smooth respect to parameter $\theta$. Denote the global objective by $\mathcal{L}(\theta)=\mathbb{E}_{x}[\mathcal{L}(x;\theta)]$. For any $\theta,\theta^\prime \in \mathbb{R}^d$,
\begin{equation}
    \begin{aligned}
        \|\nabla\mathcal{L}(\theta)-\nabla\mathcal{L}(\theta^\prime)\| \leq L\|\theta-\theta^\prime\|.
    \end{aligned}
\end{equation}
\end{assumption}

% \paragraph{Assumption 1 (L-smooth): }
% Assume the loss function $\mathcal{L}(x; \theta)$ is L-smooth respect to parameter $\theta$. Denote the global objective by $\mathcal{L}(\theta)=\mathbb{E}_{x}[\mathcal{L}(x;\theta)]$. For any $\theta,\theta^\prime \in \mathbb{R}^d$,
% \begin{equation}
%     \begin{aligned}
%         \|\nabla\mathcal{L}(\theta)-\nabla\mathcal{L}(\theta^\prime)\| \leq L\|\theta-\theta^\prime\|
%     \end{aligned}
% \end{equation}
\begin{assumption}[\textbf{Bounded-variance}]
\label{supp:ass:var}
The mini-batch first-order gradient has bounded variance
\begin{equation}
\begin{aligned}
   \mathbb{E}\|\nabla\mathcal{L}(\theta;\mathcal{B})\|^2\leq \|\nabla\mathcal{L}(\theta)\|^2+\xi^2,
\end{aligned}
\end{equation}
where $\xi^2$ is a constant.    
\end{assumption}
% \paragraph{Assumption 2 (Bounded-variance): }
% The mini-batch back propagation gradient has bounded variance: 
% \begin{equation}
% \begin{aligned}
%    \mathbb{E}\|\nabla\mathcal{L}(\theta;\mathcal{B})\|^2\leq \|\nabla\mathcal{L}(\theta)\|^2+\xi^2,
% \end{aligned}
% \end{equation}
% where $\xi^2$ is a constant.
\begin{assumption}[\textbf{Bounded-SNR}]
\label{supp:ass:SNR}
Assume that the SNR score for each direction satisfies
\begin{equation}
\label{supp:eq:boundedSNR}
    \begin{aligned}
        \max SNR_j-\min SNR_j\leq R.
    \end{aligned}
\end{equation}
\end{assumption}

\begin{proposition}
    Under Assumption \ref{supp:ass:SNR}, the lower bound and upper bound of the normalized weight $w_j$ is
    \begin{equation}
        \begin{aligned}
            \underline{w}&\leq w_j\leq\overline{w},\\
            \underline{w}&=\frac{1}{1+(q-1)e^{\frac{R}{\tau}}},\\
            \overline{w}&=\frac{e^{\frac{R}{\tau}}}{e^{\frac{R}{\tau}}+(q-1)}
        \end{aligned}
    \end{equation}
\end{proposition}

\begin{proof}
For softmax-normalized weights:
\begin{equation}
\begin{aligned}
w_j&=\frac{e^{SNR_j/\tau}}{\sum_{k=1}^qe^{SNR_k/\tau}}\\
&=\frac{1}{1+\sum_{k\neq j}^qe^{(SNR_k-SNR_j)/\tau}}
\end{aligned}
\end{equation}
Under Assumption~\ref{supp:ass:SNR},
\begin{equation}
\begin{aligned}
-R\leq SNR_k-SNR_j\leq R.
\end{aligned}
\end{equation}
Thus, We obtain the upper and lower bounds of the weights:
\begin{equation}
\begin{aligned}
\frac{1}{1+\sum_{k\neq j}^qe^{R/\tau}}\leq&w_j\leq \frac{1}{1+\sum_{k\neq j}^qe^{-R/\tau}}\\
\underline{w}=\frac{1}{1+(q-1)e^{R/\tau}}\leq&w_j\leq \frac{1}{1+(q-1)e^{-R/\tau}}=\overline{w}
\end{aligned}
\end{equation}
This complete the proof.
\end{proof}

\begin{lemma}
\label{supp:lemm:1}
Under Assumptions ~\ref{supp:ass:l-smooth}-\ref{supp:ass:SNR}, the iteration of DiZO satisfies:
\begin{equation}
\begin{aligned}
\label{supp:eq:first order}
\mathbb{E}[\nabla\mathcal{L}(\theta_{t})^\top \hat{g}_t]
&\geq\underline{w}q\|\nabla\mathcal{L}(\theta_t)\|^2-\frac{(\overline{w}-\underline{w})q\xi^2}{4}-\frac{\mu L d^\frac{3}{2}}{2}\|\nabla\mathcal{L}(\theta_{t})\|,\\
\end{aligned}
\end{equation}
\begin{equation}
    \begin{aligned}
    \label{eq:E second order_0}
\mathbb{E}[\|\hat{g}_t\|^2]
&\leq2\overline{w}qd(\|\nabla\mathcal{L}(\theta_t)\|^2+\xi^2)+\frac{\mu^2L^2d^3}{2}.
    \end{aligned}
\end{equation}
\end{lemma}

\begin{proof}As stated in Lagrange’s Mean Value Theorem,
\begin{equation}
    \begin{aligned}
        \mathcal{L}(\theta_t+\mu z_{t,j};\mathcal{B})&=\mathcal{L}(\theta_t;\mathcal{B})+\mu \nabla \mathcal{L}(\theta_t;\mathcal{B})^\top z_{t,j}+\frac{\mu^2}{2}z_{t,j}^\top\nabla^2\mathcal{L}(\theta_t^{(1)};\mathcal{B})z_{t,j}\\
        \mathcal{L}(\theta_t-\mu z_{t,j};\mathcal{B})&=\mathcal{L}(\theta_t;\mathcal{B})-\mu \nabla \mathcal{L}(\theta_t;\mathcal{B})^\top z_{t,j}+\frac{\mu^2}{2}z_{t,j}^\top\nabla^2\mathcal{L}(\theta_t^{(2)};\mathcal{B})z_{t,j}\\        
    \end{aligned}
\end{equation}
where, $\theta_t^{(1)}=\lambda_1\theta_t+(1-\lambda_1)(\theta_t+\mu z_{t,j})$, $\theta_t^{(2)}=\lambda_2\theta_t+(1-\lambda_2)(\theta_t-\mu z_{t,j})$. 
Therefore, the finite difference can be written as:
\begin{equation}
    \begin{aligned}
        \Delta_\mu(z_{t,j})&=\frac{\mathcal{L}(\theta_t+\mu z_{t,j};\mathcal{B})-\mathcal{L}(\theta_t-\mu z_{t,j};\mathcal{B})}{2\mu}\\
        &=\nabla \mathcal{L}(\theta_t;\mathcal{B})^\top z_{t,j}+\frac{\mu}{4}(z_{t,j}^\top\nabla^2\mathcal{L}(\theta_t^{(1)};\mathcal{B})z_{t,j}-z_{t,j}^\top\nabla^2\mathcal{L}(\theta_t^{(2)};\mathcal{B})z_{t,j})\\  
    \end{aligned}
\end{equation}
\paragraph{Bias of DiZO}
Substituting the above expression into the DiZO weighted gradient $\hat{g_t}=\Sigma_{j}^qw_j\Delta_\mu(z_{t,j})z_{t,j}$ and calculating the mathematical expectation with respect to the randomness of the direction yields:
\begin{equation}
\begin{aligned}
\mathbb{E}[\hat{g_t}]&=\sum_j^q \mathbb{E}\Big[w_j\Big(\nabla \mathcal{L}(\theta_t;\mathcal{B})^\top z_{t,j}\Big)z_{t,j}\Big]+\frac{\mu}{4}\sum_j^q\mathbb{E}\Big[w_j(z_{t,j}^\top\nabla^2\mathcal{L}(\theta_t^{(1)};\mathcal{B})z_{t,j}-z_{t,j}^\top\nabla^2\mathcal{L}(\theta_t^{(2)};\mathcal{B})z_{t,j})z_{t,j}\Big].\\ 
\end{aligned}
\end{equation}
For the second-order Hessian error term, it follows from the L-smooth that,
\begin{equation}
\begin{aligned}
|(z_{t,j}^\top\nabla^2\mathcal{L}(\theta_t^{(1)};\mathcal{B})z_{t,j}
-z_{t,j}^\top\nabla^2\mathcal{L}(\theta_t^{(2)};\mathcal{B})z_{t,j})|&\leq|z_{t,j}^\top\nabla^2\mathcal{L}(\theta_t^{(1)};\mathcal{B})z_{t,j}|+|z_{t,j}^\top\nabla^2\mathcal{L}(\theta_t^{(2)};\mathcal{B})z_{t,j}|\\
&\leq 2L\parallel z_{t,j}\parallel^2=2Ld
\end{aligned}
\end{equation}
Thus, the finite-difference residuals satisfy:
\begin{equation}
\begin{aligned}
\label{eq:Bu}
\left\|\frac{\mu}{4}\sum_j^q\mathbb{E}\Big[w_j(z_{t,j}^\top\nabla^2\mathcal{L}(\theta_t^{(1)};\mathcal{B})z_{t,j}-z_{t,j}^\top\nabla^2\mathcal{L}(\theta_t^{(2)};\mathcal{B})z_{t,j})z_{t,j}\Big]\right\|
\leq \frac{\mu}{4}\sum_j^qw_j(2Ld)\sqrt d=\frac{\mu Ld^{\frac{3}{2}}}{2}=O(\mu)
\end{aligned}
\end{equation}
For convenience, we denote:
\begin{equation}
\begin{aligned}
B_\mu&=\frac{\mu}{4}\sum_j^q\mathbb{E}\Big[w_j(z_{t,j}^\top\nabla^2\mathcal{L}(\theta_t^{(1)};\mathcal{B})z_{t,j}-z_{t,j}^\top\nabla^2\mathcal{L}(\theta_t^{(2)};\mathcal{B})z_{t,j})z_{t,j}\Big]\\
b_{\mu,j}^{(t)}&=\frac{\mu}{4}(z_{t,j}^\top\nabla^2\mathcal{L}(\theta_t^{(1)};\mathcal{B})z_{t,j}-z_{t,j}^\top\nabla^2\mathcal{L}(\theta_t^{(2)};\mathcal{B})z_{t,j}).
\end{aligned}
\end{equation}
So that, $\parallel B_\mu \parallel \leq \frac{\mu Ld^\frac{3}{2}}{2}, |b_{\mu,j}^{(t)}|\leq \frac{\mu Ld}{2}, \Delta_\mu(z_{t,j})=\nabla \mathcal{L}(\theta_t;\mathcal{B})^\top z_{t,j}+b_{\mu,j}^{(t)}$

Therefore, the bias of the DiZO gradient relative to the BP gradient satisfies:
\begin{equation}
\begin{aligned}
    \mathbb{E}[\hat{g_t}]&=\sum_j^q \mathbb{E}\Big[w_j\Big(\nabla \mathcal{L}(\theta_t;\mathcal{B})^\top z_{t,j}\Big)z_{t,j}\Big]+B_\mu.\\
    &=\sum_j^q \mathbb{E}\Big[(w_j-\frac{1}{q})\Big(\nabla \mathcal{L}(\theta_t;\mathcal{B})^\top z_{t,j}\Big)z_{t,j}\Big]+\frac{1}{q}\sum_j^q \mathbb{E}\Big[\Big(\nabla \mathcal{L}(\theta_t;\mathcal{B})^\top z_{t,j}\Big)z_{t,j}\Big]+B_\mu\\
    &=\sum_j^q \mathbb{E}\Big[(w_j-\frac{1}{q})\Big(\nabla \mathcal{L}(\theta_t;\mathcal{B})^\top z_{t,j}\Big)z_{t,j}\Big]+\mathbb{E}\Big[z_{t,j}z_{t,j}^\top\Big]\nabla \mathcal{L}(\theta_t;\mathcal{B}) +B_\mu\\
    &=\nabla \mathcal{L}(\theta_t;\mathcal{B})+B_\mu+\sum_j^q \mathbb{E}\Big[(w_j-\frac{1}{q})\Big(\nabla \mathcal{L}(\theta_t;\mathcal{B})^\top z_{t,j}\Big)z_{t,j}\Big].
\end{aligned}
\end{equation}
DiZO's bias is related to finite difference errors and non-uniform weighting.     
\paragraph{Effective First-Order Descent}Next, we will prove the magnitude of its effective first-order descent:
\begin{equation}
\begin{aligned}
\label{eq:fo2}
\nabla\mathcal{L}(\theta_{t})^\top \hat{g}_t&=\sum_jw_j\Delta_\mu(z_j)\nabla\mathcal{L}(\theta_{t})^\top z_{t,j}\\
&= \sum_jw_j(\nabla\mathcal{L}(\theta_t;\mathcal{B})^\top z_{t,j}+b_{\mu,j}^{(t)})\nabla\mathcal{L}(\theta_{t})^\top z_{t,j}\\
&=\sum_j(w_j-\underline{w})\Big(\nabla\mathcal{L}(\theta_t)^\top z_{t,j}+\epsilon_t^\top z_{t,j}\Big)(\nabla\mathcal{L}(\theta_{t})^\top z_{t,j})+\underline{w}\sum_j\Big(\nabla\mathcal{L}(\theta_t)^\top z_{t,j}+\epsilon_t^\top z_{t,j}\Big)(\nabla\mathcal{L}(\theta_{t})^\top z_{t,j})\\
&\quad+\sum_jw_jb_{\mu,j}^{(t)}(\nabla\mathcal{L}(\theta_{t})^\top z_{t,j})\\
&\geq \underline{w}\sum_j\Big((\nabla\mathcal{L}(\theta_t)^\top z_{t,j})^2+(\epsilon_t^\top z_{t,j})(\nabla\mathcal{L}(\theta_{t})^\top z_{t,j})\Big)-(\overline{w}-\underline{w})\sum_j\frac{(\epsilon_t^\top z_{t,j})^2}{4}\\
 &\quad+\sum_jw_jb_{\mu,j}^{(t)}(\nabla\mathcal{L}(\theta_{t})^\top z_{t,j})
\end{aligned}
\end{equation}
For any case, $(\nabla \mathcal{L}(\theta_t)^\top z_{t,j}+\epsilon_t^\top z_{t,j})(\nabla \mathcal{L}(\theta_t)^\top z_{t,j})\geq-\frac{(\epsilon_t^\top z_{t,j})^2}{4}$, thus,
\begin{equation}
\begin{aligned}
\label{eq:fo1}
\nabla\mathcal{L}(\theta_{t})^\top \hat{g}_t
&=\sum_j(w_j-\underline{w})\Big(\nabla\mathcal{L}(\theta_t)^\top z_{t,j}+\epsilon_t^\top z_{t,j}\Big)(\nabla\mathcal{L}(\theta_{t})^\top z_{t,j})+\underline{w}\sum_j\Big(\nabla\mathcal{L}(\theta_t)^\top z_{t,j}+\epsilon_t^\top z_{t,j}\Big)(\nabla\mathcal{L}(\theta_{t})^\top z_{t,j})\\
&\quad+\sum_jw_jb_{\mu,j}^{(t)}(\nabla\mathcal{L}(\theta_{t})^\top z_{t,j})\\
&\geq\sum_j(w_j-\underline{w})\Big(-\frac{(\epsilon_t^\top z_{t,j})^2}{4}\Big)+\underline{w}\sum_j\Big(\nabla\mathcal{L}(\theta_t)^\top z_{t,j}+\epsilon_t^\top z_{t,j}\Big)(\nabla\mathcal{L}(\theta_{t})^\top z_{t,j})\\
&\quad+\sum_jw_jb_{\mu,j}^{(t)}(\nabla\mathcal{L}(\theta_{t})^\top z_{t,j})\\
&\geq \underline{w}\sum_j\Big((\nabla\mathcal{L}(\theta_t)^\top z_{t,j})^2+(\epsilon_t^\top z_{t,j})(\nabla\mathcal{L}(\theta_{t})^\top z_{t,j})\Big)-(\overline{w}-\underline{w})\sum_j\frac{(\epsilon_t^\top z_{t,j})^2}{4}\\
 &\quad+\sum_jw_jb_{\mu,j}^{(t)}(\nabla\mathcal{L}(\theta_{t})^\top z_{t,j})
\end{aligned}
\end{equation}

Utilizing equation ~\ref{eq:Bu}, we can further obtain:
\begin{equation}
\begin{aligned}
\left|\sum_jw_jb_{\mu,j}^{(t)}(\nabla\mathcal{L}(\theta_{t})^\top z_{t,j})\right|&\leq\sum_jw_j \left|b_{\mu,j}^{(t)}(\nabla\mathcal{L}(\theta_{t})^\top z_{t,j}) \right| \leq\frac{\mu L d^\frac{3}{2}}{2}\parallel\nabla\mathcal{L}(\theta_{t})\parallel
\end{aligned}
\end{equation}
Therefore, the first-order decline can be written as,
\begin{equation}
\begin{aligned}
\label{eq:fo}
\nabla\mathcal{L}(\theta_{t})^\top \hat{g}_t
&\geq \underline{w}\sum_j\Big((\nabla\mathcal{L}(\theta_t)^\top z_{t,j})^2+(\epsilon_t^\top z_{t,j})(\nabla\mathcal{L}(\theta_{t})^\top z_{t,j})\Big)-(\overline{w}-\underline{w})\sum_j\frac{(\epsilon_t^\top z_{t,j})^2}{4}\\
&\quad-\frac{\mu L d^\frac{3}{2}}{2}\parallel\nabla\mathcal{L}(\theta_{t})\parallel
\end{aligned}
\end{equation}
Since the random errors $\epsilon_t$ and $z_{t,j}\sim\{+1,-1\}^d$ are independent of each other and $\mathbb{E}[\epsilon_t]=0, \mathbb{E}[zz^\top]=I_d$, taking the mathematical expectation of the random variables on both sides of the equation ~\ref{eq:fo} yields:
\begin{equation}
\begin{aligned}
\label{eq:E first order}
\mathbb{E}[\nabla\mathcal{L}(\theta_{t})^\top \hat{g}_t]
&\geq \underline{w}\sum_j\mathbb{E}\Big((\nabla\mathcal{L}(\theta_t)^\top z_{t,j})^2\Big)+\underline{w}\sum_j\mathbb{E}[(\epsilon_t^\top z_{t,j})(\nabla\mathcal{L}(\theta_{t})^\top z_{t,j})]\\
&\quad-(\overline{w}-\underline{w})\sum_j\frac{\mathbb{E}[(\epsilon_t^\top z_{t,j})^2]}{4}-\frac{\mu L d^\frac{3}{2}}{2}\parallel\nabla\mathcal{L}(\theta_{t})\parallel\\
&=\underline{w}q\parallel\nabla\mathcal{L}(\theta_t)\parallel^2-(\overline{w}-\underline{w})\sum_j\frac{\parallel\epsilon_t\parallel^2}{4}-\frac{\mu L d^\frac{3}{2}}{2}\parallel\nabla\mathcal{L}(\theta_{t})\parallel\\
&\geq\underline{w}q\parallel\nabla\mathcal{L}(\theta_t)\parallel^2-\frac{(\overline{w}-\underline{w})q\xi^2}{4}-\frac{\mu L d^\frac{3}{2}}{2}\parallel\nabla\mathcal{L}(\theta_{t})\parallel\\
&\geq\underline{w}q\parallel\nabla\mathcal{L}(\theta_t)\parallel^2-\frac{(\overline{w}-\underline{w})q\xi^2}{4}-\frac{\mu^2L^2d^3}{8\underline{w}q}-\frac{\underline{w}q\parallel\nabla\mathcal{L}(\theta_{t})\parallel^2}{2}\\
&=\frac{\underline{w}q\parallel\nabla\mathcal{L}(\theta_{t})\parallel^2}{2}-\frac{(\overline{w}-\underline{w})q\xi^2}{4}-\frac{\mu^2L^2d^3}{8\underline{w}q}
\end{aligned}
\end{equation}

\paragraph{The Norm of DiZO}
Since the squared norm is a convex function, and $\Sigma_jw_j=1, w_j>0$, by Jensen’s inequality,
\begin{equation}
    \begin{aligned}
    \label{eq:E second order_1}
\mathbb{E}[\parallel\hat{g}_t\parallel^2]&=\mathbb{E}[\parallel \Sigma_jw_j\Delta_\mu(z_j)z_j\parallel^2]\\
&\leq\Sigma_j\mathbb{E}[w_j\parallel \Delta_\mu(z_j)z_j\parallel^2]\\
&=\Sigma_j\mathbb{E}[w_j\Delta_\mu(z_j)^2d]\\
&=\Sigma_j\mathbb{E}[w_j(\nabla\mathcal{L}(\theta_t;\mathcal{B})^\top z_{t,j}+b_{\mu,j}^{(t)})^2d]\\
&\leq 2d\mathbb{E}[\Sigma_jw_j(\nabla\mathcal{L}(\theta_t;\mathcal{B})^\top z_{t,j})^2]+ 2d\mathbb{E}[\Sigma_jw_j(b_{\mu,j}^{(t)})^2]\\
&\leq2\overline{w}qd\parallel\nabla\mathcal{L}(\theta_t;\mathcal{B})\parallel^2+\frac{\mu^2L^2d^3}{2}\\
&\leq2\overline{w}qd(\parallel\nabla\mathcal{L}(\theta_t)\parallel^2+\xi^2)+\frac{\mu^2L^2d^3}{2}.
    \end{aligned}
\end{equation}
This complete the proof of Lemma~\ref{supp:lemm:1} 
\end{proof}

\begin{theorem}[\textbf{Convergence of DiZO}]
\label{supp:thm:dizo-convergence}
Assume that A\ref{supp:ass:l-smooth}-A\ref{supp:ass:SNR} hold. With training time $T$ and learning rate $\eta=q\underline{w}/\Big({2Lq\overline{w}d+2\sqrt{(Lq\overline{w}d)^2+\frac{TM}{\mathcal{L}(\theta_0)-\mathcal{L}(\theta^\star)}}}\Big)$, then the iteration of DiZO satisfies:
% \begin{equation}
%     \begin{aligned}
%     \label{eq:convergence}
%         \frac{1}{T}\sum_0^T\mathbb{E}[\|\nabla\mathcal{L}(\theta_t)\|^2]
%         &\leq \frac{(\overline{w}-\underline{w})\xi^2}{2\underline{w}}+\frac{L^2d^3\mu^2}{4q^2\underline{w}^2}\\
%         &\quad+\frac{8}{q^2\underline{w}^2}\sqrt{\frac{(\mathcal{L}(\theta_0)-\mathcal{L}(\theta^\star))M}{T}}\\
%         &\quad+\frac{16L\overline{w}d(\mathcal{L}(\theta_0)-\mathcal{L}(\theta^\star))}{q\underline{w}^2T}
%     \end{aligned}
% \end{equation}
\begin{equation}
\begin{aligned}
\frac{1}{T}\!\sum_0^{T-1}\!\mathbb{E}[\|\nabla\mathcal{L}(\theta_t)\|^2]\!\leq\! O\Big(\!\frac{\sqrt{M}}{\underline{w}^2\sqrt{T}}\!\Big)\!+\!O\Big(\!\frac{\overline{w}\!-\!\underline{w}}{\underline{w}}\xi^2\!\Big)\!+\!O(\mu^2),        
\end{aligned}
\end{equation}
where $M=\big(2Lq^3\underline{w}\overline{w}(\overline{w}+\underline{w})d\xi^2+L^3\mu^2(q^2\underline{w}^2d^3+q\overline{w}d^4)\big)/16$.
\end{theorem}
\begin{proof}
By the Standard Descent Lemma, we know that,
\begin{equation}
\begin{aligned}
\label{eq:decent lemma}
\mathcal{L}(\theta_{t+1})\leq \mathcal{L}(\theta_{t})-\eta\nabla\mathcal{L}(\theta_{t})^\top \hat{g}_t+\frac{L\eta^2}{2}\parallel\hat{g}_t\parallel^2
\end{aligned}
\end{equation}
Substituting Equations ~\ref{eq:E second order_1} and ~\ref{eq:E first order} into the descent lemma and taking the expected value of the random variable yields,
\begin{equation}
\begin{aligned}
\mathbb{E}[\mathcal{L}(\theta_{t+1})]&\leq \mathbb{E}[\mathcal{L}(\theta_{t})]-\eta\frac{\underline{w}q\parallel\nabla\mathcal{L}(\theta_{t})\parallel^2}{2}+\eta\frac{(\overline{w}-\underline{w})q\xi^2}{4}+\eta\frac{\mu^2L^2d^3}{8\underline{w}q}\\
&\quad+L\eta^2\overline{w}qd(\parallel\nabla\mathcal{L}(\theta_t)\parallel^2+\xi^2)+\frac{\mu^2\eta^2L^3d^3}{4}
\end{aligned}
\end{equation}
The objective function remains decreasing when $0<\eta<\frac{\underline{w}}{2Ld\overline{w}}$, thus,
\begin{equation}
\begin{aligned}
\label{eq:eta}
\tilde{\eta}\parallel\nabla\mathcal{L}(\theta_t)\parallel^2&\leq \mathbb{E}[\mathcal{L}(\theta_{t})]-\mathbb{E}[\mathcal{L}(\theta_{t+1})]+\eta\frac{(\overline{w}-\underline{w})q\xi^2}{4}+\eta\frac{\mu^2L^2d^3}{8\underline{w}q}+\frac{\mu^2\eta^2L^3d^3}{4}+L\eta^2\overline{w}qd\xi^2
\end{aligned}
\end{equation}
where $\tilde{\eta}=\frac{\eta\underline{w}q}{2}-L\eta^2\overline{w}qd$.
By summing the equation (\ref{eq:eta}) over time steps and defining optimal value of the objective function $\mathcal{L}(\theta^*)= \min_{\theta}\mathcal{L}(\theta)$ we obtain,
\begin{equation}
    \begin{aligned}
    \label{eq:eta2}
        \frac{1}{T}\sum_0^{T-1}\mathbb{E}[\parallel\nabla\mathcal{L}(\theta_t)\parallel^2]
        &\leq\frac{\mathcal{L}(\theta_{0})-\mathcal{L}(\theta^*)}{T\tilde{\eta}}+\frac{\eta(\overline{w}-\underline{w})q\xi^2}{4\tilde{\eta}}+\frac{\eta\mu^2L^2d^3}{8\underline{w}q\tilde{\eta}}+\frac{\mu^2\eta^2L^3d^3}{4\tilde{\eta}}+\frac{L\eta^2\overline{w}qd\xi^2}{\tilde{\eta}}
    \end{aligned}
\end{equation}
To obtain the optimal convergence bound, we differentiate the formula w.r.t. $\eta$,
select $\eta^\star=\frac{\frac{q\underline{w}}{2}}{Lq\overline{w}d+\sqrt{(Lq\overline{w}d)^2+\frac{TM}{\mathcal{L}(\theta_0)-\mathcal{L}(\theta^\star)}}}$ , and obtain the convergence bound:
\begin{equation}
    \begin{aligned}
    \label{eq:convergence}
        \frac{1}{T}\sum_0^{T-1}\mathbb{E}[\parallel\nabla\mathcal{L}(\theta_t)\parallel^2]
        &\leq \frac{(\overline{w}-\underline{w})\xi^2}{2\underline{w}}+\frac{L^2d^3\mu^2}{4q^2\underline{w}^2}+\frac{8}{q^2\underline{w}^2}\sqrt{\frac{(\mathcal{L}(\theta_0)-\mathcal{L}(\theta^\star))M}{T}}+\frac{16L\overline{w}d(\mathcal{L}(\theta_0)-\mathcal{L}(\theta^\star))}{q\underline{w}^2T}
    \end{aligned}
\end{equation}
where $M=\frac{Lq^3\underline{w}\overline{w}(\overline{w}+\underline{w})d\xi^2}{8}+\frac{L^3\mu^2(q^2\underline{w}^2d^3+q\overline{w}d^4)}{16}$.
This completes the proof.
\end{proof}

\FloatBarrier
\section{Empirical Analysis on the Descending Advantage of DiZO}
\label{app:descent}

To isolate the effect of DiZO's directional reweighting, we analyze the one-step change in the global objective $\mathcal{L}(\theta)$. For the update $\theta_{t+1}=\theta_t-\eta\hat{g}t$, Taylor's theorem gives:

\begin{equation}
\begin{aligned}
\label{eq:decent_expansion}
\mathcal{L}(\theta_{t+1})=\mathcal{L}(\theta_t-\eta\hat{g}_t)=\mathcal{L}(\theta_{t})-\eta\nabla\mathcal{L}(\theta_{t})^\top \hat{g}_t+\frac{\eta^2}{2}\hat{g}_t^\top\nabla^2\mathcal{L}(\widetilde{\theta_t})\hat{g}_t
\end{aligned}
\end{equation}
where $\widetilde{\theta_t}$ lies on the line segment between $\theta_t$ and $\theta_{t+1}$. Our ZO experiments use learning rates $\eta$ in the range $[10^{-8},10^{-3}]$. Thus, we use $\nabla\mathcal{L}(\theta_t)^\top\hat{g}_t$ as a leading-order diagnostic of gradient quality. Because DiZO and the uniform baseline are evaluated at the same parameter iterate using identical mini-batches, perturbation directions, and directional finite differences, their comparison isolates the effect of directional reweighting.
We quantify the gain from directional reweighting as
\begin{equation}
\label{eq}
\begin{aligned}
\text{DiZO:}&\quad \nabla\mathcal{L}(\theta_t)^\top\hat{g}_t^{DiZO}=\sum_{j=1}^qw_j\nabla\mathcal{L}(\theta_t)^\top\Delta_{\mu}(z_j)z_j\\
    \text{MeZO ($q=4$):}&\quad \nabla\mathcal{L}(\theta_t)^\top\hat{g}_t^{uniform}=\frac{1}{q}\sum_{j=1}^q\nabla\mathcal{L}(\theta_t)^\top\Delta_{\mu}(z_j)z_j\\
    &\quad\Delta_t=\nabla\mathcal{L}(\theta_t)^\top\hat{g}_t^{DiZO}-\nabla\mathcal{L}(\theta_t)^\top\hat{g}_t^{uniform}=\sum_{j=1}^q\Big(w_j-\frac{1}{q}\Big)\nabla\mathcal{L}(\theta_t)^\top\Delta_{\mu}(z_j)z_j\\
\end{aligned}
\end{equation}
Under the same learning rate, $\Delta_t>0$ indicates that DiZO yields a larger predicted first-order decrease than uniform weighting.

\begin{figure}[!htbp]
    \centering
    \includegraphics[width=1\linewidth]{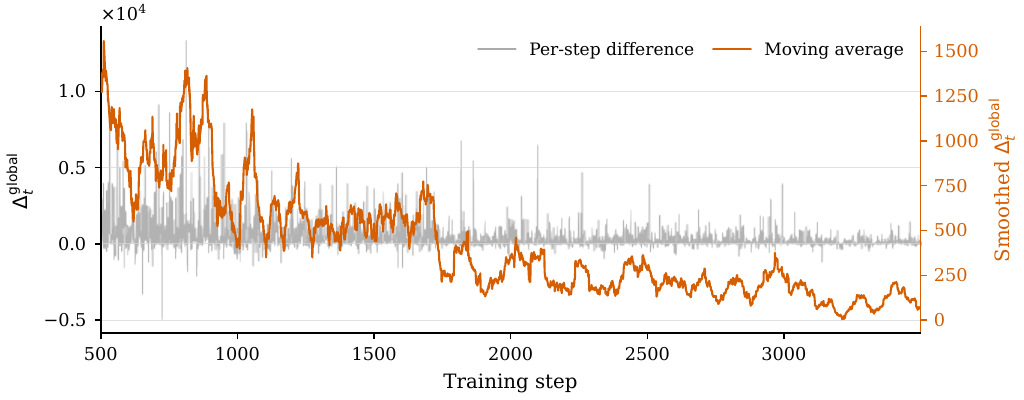}
    \caption{$\Delta_t$ between DiZO and uniform weighting over the first 3,000 optimization steps on SST-2 with OPT-1.3B. The raw per-step values and their moving average are shown. Positive values indicate stronger alignment with the reference full-batch gradient for DiZO.}
    \label{fig:Advantage}
\end{figure}

For this analysis, we construct SST-2 training, validation, and test subsets containing 1,000, 500, and 1,000 examples, respectively, and fine-tune OPT-1.3B. At each of the first 3,000 optimization steps, we compute the full-batch BP gradient over the 1,000-example training subset as the reference global gradient. We then construct the central finite-difference matrix $\boldsymbol{\Delta}_\mu$ from the current mini-batch, compute the DiZO direction weights, and evaluate $\Delta_t$. Both estimators use the same perturbation directions and finite-difference estimates, differing only in their aggregation weights. The results are shown in the Figure~\ref{fig:Advantage}.

As shown in Figure~\ref{fig:Advantage}, $\Delta_t$ is positive at nearly every evaluated step. This result indicates that DiZO's SNR-based weighting assigns greater aggregate importance to directions that contribute more strongly to global-gradient alignment, thereby producing a larger leading-order decrease than uniform $q=4$ aggregation. This observation provides direct empirical support for the proposed reweighting mechanism and is consistent with the faster loss reduction achieved by DiZO.

\FloatBarrier
\section{Pseudocode of DiZO}
\label{app:pseudocode}
The complete pseudocode for the DiZO algorithm is as Algorithm~\ref{alg:intruder}.
\begin{algorithm}[!htbp]
\caption{DiZO Algorithm}
\label{alg:intruder}
\noindent\textbf{Input:} model parameters $\theta$, loss function $\mathcal{L}(\theta;\mathcal{B})\in\mathbb{R}^B$, step budget $T$, perturbation scale $\mu$, learning rate $\eta$, hard/easy ratio $(\alpha,\beta)$, temperature $\tau$.\par
\begin{enumerate}[label=\scriptsize\arabic*:,leftmargin=1.9em,itemsep=0pt,parsep=0pt,topsep=3pt]
\item \textbf{for} $t=1, ... ,T$ \textbf{do}
\item \hspace*{1em}Sample batch $\mathcal{B}\subset D$
\item \hspace*{1em}Initialize $\boldsymbol{\Delta}_t\in\mathbb{R}^{B\times q}$
\item \hspace*{1em}$\theta\gets\theta_t$
\item \hspace*{1em}\textbf{for} $j=1,...,q$ \textbf{do}
\item \hspace*{2em}Sample random seed $s$
\item \hspace*{2em}$\theta \gets \operatorname{PerturbParameters}(\theta, \mu, s_j)$
\item \hspace*{2em}$L^+ \gets \mathcal{L}(\theta;\mathcal{B})$
\item \hspace*{2em}$\theta \gets \operatorname{PerturbParameters}(\theta, -2\mu, s_j)$
\item \hspace*{2em}$L^{-} \gets \mathcal{L}(\theta;\mathcal{B})$
\item \hspace*{2em}$\theta \gets \operatorname{PerturbParameters}(\theta, \mu, s_j)$
\item \hspace*{2em}$\Delta_t[:,j]{\gets (L^+-L^-)/(2\mu)}$
\item \hspace*{1em}\textbf{end for}
\item \hspace*{1em}$\sigma^2_c\gets \operatorname{Var}_{j\in\{1,2,...,q\}}(\Delta_{\mu}[i,:])$
\item \hspace*{1em}$\Delta_\mu^{\mathcal{B}_{hard}}\gets \operatorname{Select}\big(
\boldsymbol{\Delta}_{\mu},\alpha,\boldsymbol{\sigma}_c^2,\textsc{Descending}\big)$
\item \hspace*{1em}$\Delta_\mu^{\mathcal{B}_{easy}}\gets \operatorname{Select}\big(
\boldsymbol{\Delta}_{\mu},\beta,\boldsymbol{\sigma}_c^2,\textsc{Ascending}\big)$
\item \hspace*{1em}$S_j\gets \operatorname{Mean}(\Delta_\mu^{\mathcal{B}_{hard}}[:,j]),j=1,...,q$
\item \hspace*{1em}$N_j\gets \operatorname{Var}(\Delta_\mu^{\mathcal{B}_{easy}}[:,j]),j=1,...,q$
\item \hspace*{1em}$SNR_j\gets |S_j|/\sqrt{N_j}, j=1,...,q$
\item \hspace*{1em}$w_j\gets \operatorname{softmax}(SNR_j), \quad j=1,...,q$
\item \hspace*{1em}Estimate gradient: $\hat{g}(\theta)=\sum_j^qw_j\Delta_\mu z_j$
\item \hspace*{1em}$\theta_{t+1}\gets\theta_t-\eta\hat{g}(\theta_t)$
\item \textbf{end for}
\item \textbf{function} \textsc{Select}($\boldsymbol{\Delta}_{\mu},                r,\boldsymbol{\sigma}_c^2,\mathrm{order}$)
\item \hspace*{1em}$B \gets \operatorname{length}(\boldsymbol{\sigma}_c^2)$
\item \hspace*{1em}$k \gets \lceil rB\rceil$
\item \hspace*{1em}$\pi \gets
    \operatorname{argsort}(\boldsymbol{\sigma}_c^2,\mathrm{order})$
\item \hspace*{1em}\textbf{return}
    $\boldsymbol{\Delta}_{\mu}
    [\pi_{1:k},:]$
\item \textbf{end function}
\item \textbf{function} \textsc{PerturbParameters}($\theta, \mu, s$)
\item \hspace*{1em}Reset random number generator with seed s
\item \hspace*{1em}\textbf{for} $\theta_i \in \theta$ \textbf{do}
\item \hspace*{2em}$z\sim \operatorname{Uniform}\{+1,-1\}$
\item \hspace*{2em}$\theta_i\gets\theta_i+\mu z$
\item \hspace*{1em}\textbf{end for}
\item \hspace*{1em}\textbf{return} $\theta$
\item \textbf{end function}
\end{enumerate}
\noindent\textbf{Output:} Optimized parameters $\theta_T$
\end{algorithm}

\FloatBarrier
\section{More Analysis on the SNR Score}
\label{app:snr}
We fine-tuned OPT-1.3B separately on SST-2, BoolQ, and WIC. For each task, we randomly sampled mini-batches of 64 examples and constructed a finite-difference matrix $\Delta_{\mu}\in \mathbb{R}^{64\times100}$ for each mini-batch using 100 independently sampled Rademacher perturbation directions. We then computed the direction-wise SNR statistics used by DiZO from these matrices.
\subsection{More Results on Cross-direction Variance}
\begin{figure}[!htbp]
    \centering
    \includegraphics[width=1\linewidth]{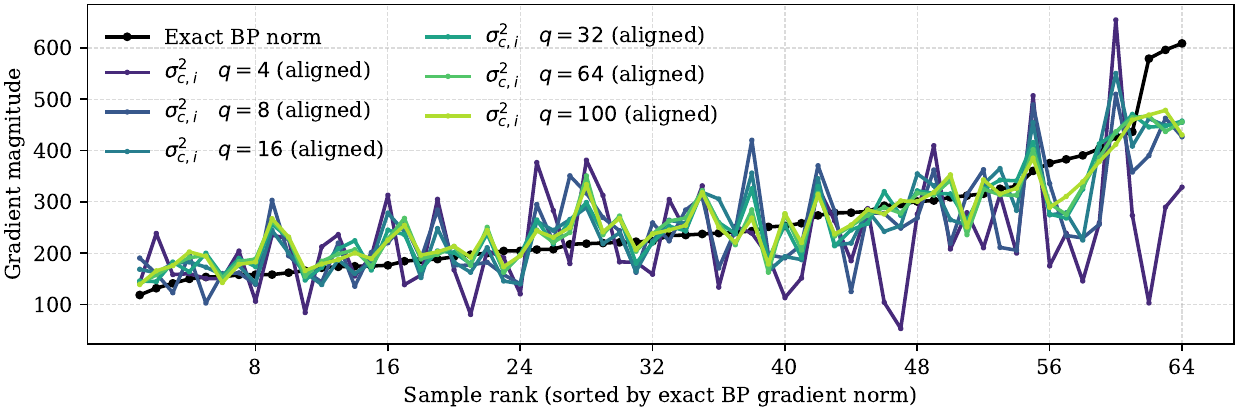}
    \caption{$\sigma^2_{c,i}$ vs. $\parallel\nabla\mathcal{L}(\theta;x_i)\parallel^2$  on WIC}
    \label{fig:WIC_Var_norm}
\end{figure}

\begin{figure}[!htbp]
    \centering
    \includegraphics[width=1\linewidth]{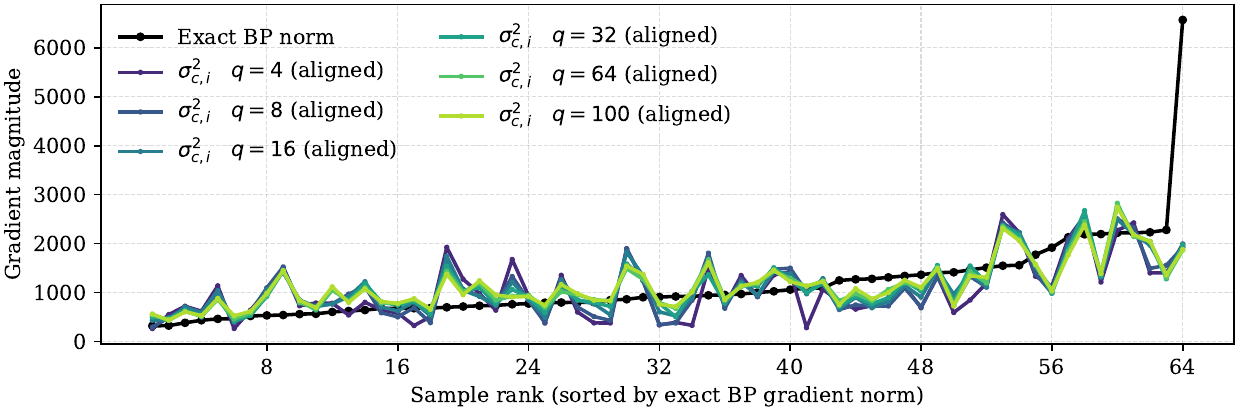}
    \caption{$\sigma^2_{c,i}$ vs. $\parallel\nabla\mathcal{L}(\theta;x_i)\parallel^2$  on BoolQ}
    \label{fig:BoolQ_Var_norm}
\end{figure}

We use the cross-directional variance $\sigma^2_{c,i}=\operatorname{Var}_z(\Delta_{\mu,i:})$ of each sample in the difference matrix as a proxy for $\parallel\nabla\mathcal{L}(\theta;x_i)\parallel^2$ of each sample. We select the first $q=4, 16, 32, 64, 100$ directions out of 100, calculate $\sigma^2_{c,i}$ of each sample, and then compared it to the $\parallel\nabla\mathcal{L}(\theta;x_i)\parallel^2$. After sorting the samples in ascending order by $\parallel\nabla\mathcal{L}(\theta;x_i)\parallel^2$, the results of the $\sigma^2_{c,i}$ versus $\parallel\nabla\mathcal{L}(\theta;x_i)\parallel^2$ are shown in the Figure~\ref{fig:WIC_Var_norm} and~\ref{fig:BoolQ_Var_norm}.

\begin{figure}[!htbp]
    \centering
    \includegraphics[width=1\linewidth]{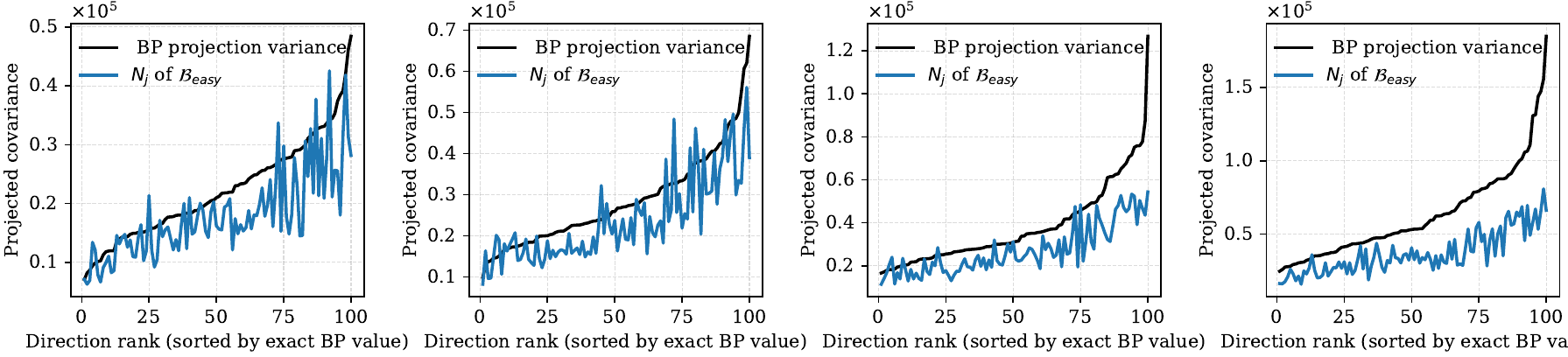}
    \parbox{1\linewidth}{%
    \makebox[0.25\linewidth][c]{\small (a) $\beta=0.4$}\hfill
    \makebox[0.25\linewidth][c]{\small (b) $\beta=0.6$}\hfill
    \makebox[0.25\linewidth][c]{\small (c) $\beta=0.8$}\hfill
    \makebox[0.25\linewidth][c]{\small (d) $\beta=1.0$}
  }    
    \caption{Comparison of $N_j\!=\!\operatorname{Var}_{x\in\mathcal{B}_{\mathrm{easy}}}
    (\boldsymbol{\Delta}_{\mu,:j})$ and $z_j^\top\Sigma_x^{easy}z_j$ on WIC over 100 directions sorted by $z_j^\top\Sigma_x^{easy}z_j$}
    \label{fig:WIC_Var_nois}
\end{figure}

\begin{figure}[!htbp]
    \centering
    \includegraphics[width=1\linewidth]{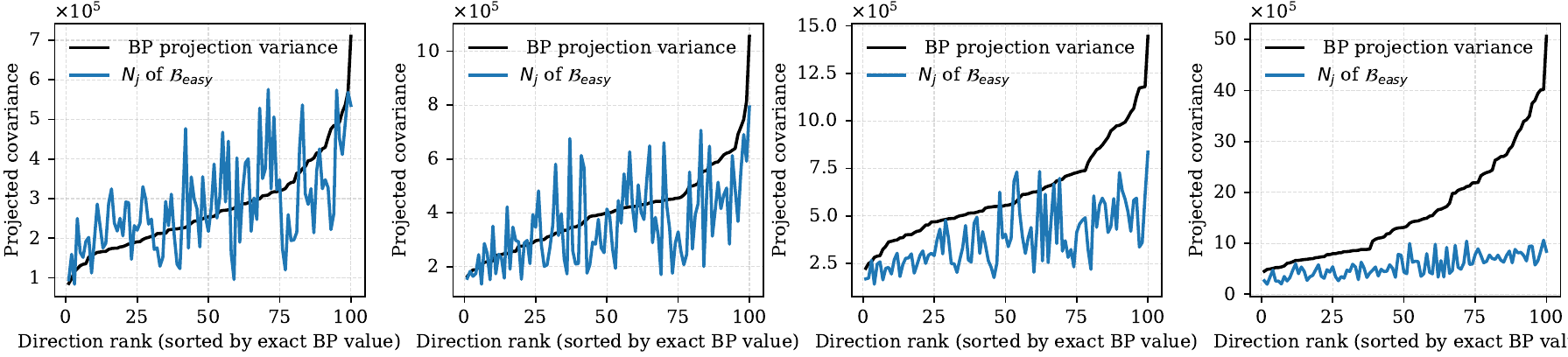}
    \parbox{1\linewidth}{%
    \makebox[0.25\linewidth][c]{\small (a) $\beta=0.4$}\hfill
    \makebox[0.25\linewidth][c]{\small (b) $\beta=0.6$}\hfill
    \makebox[0.25\linewidth][c]{\small (c) $\beta=0.8$}\hfill
    \makebox[0.25\linewidth][c]{\small (d) $\beta=1.0$}
  } 
    \caption{Comparison of $N_j\!=\!\operatorname{Var}_{x\in\mathcal{B}_{\mathrm{easy}}}
    (\boldsymbol{\Delta}_{\mu,:j})$ and $z_j^\top\Sigma_x^{easy}z_j$ on BoolQ over 100 directions sorted by $z_j^\top\Sigma_x^{easy}z_j$}
    \label{fig:BoolQ_Var_nois}
\end{figure}
\subsection{More Results on Cross-sample Variance}
We estimate the heterogeneity $z_j^\top\Sigma_xz_j$ along direction $z_j$ using the variance of $\Delta_\mu$ for each sample in each perturbation direction. We sort the samples based on true BP gradient norm $\parallel\nabla\mathcal{L}(\theta;x_i)\parallel$ and then select easiest subset $\mathcal{B}_{easy}$ using different ratios $\beta=0.2,0.4,0.6,0.8,1.0$. The results are displayed in Figure~\ref{fig:WIC_Var_nois}-\ref{fig:BoolQ_Var_nois}. 

\subsection{SNR Score of Directions on Different Tasks}
\begin{figure}[!htbp]
    \centering
    \begin{subfigure}[b]{0.32\linewidth}
        \centering
        \includegraphics[width=\linewidth]{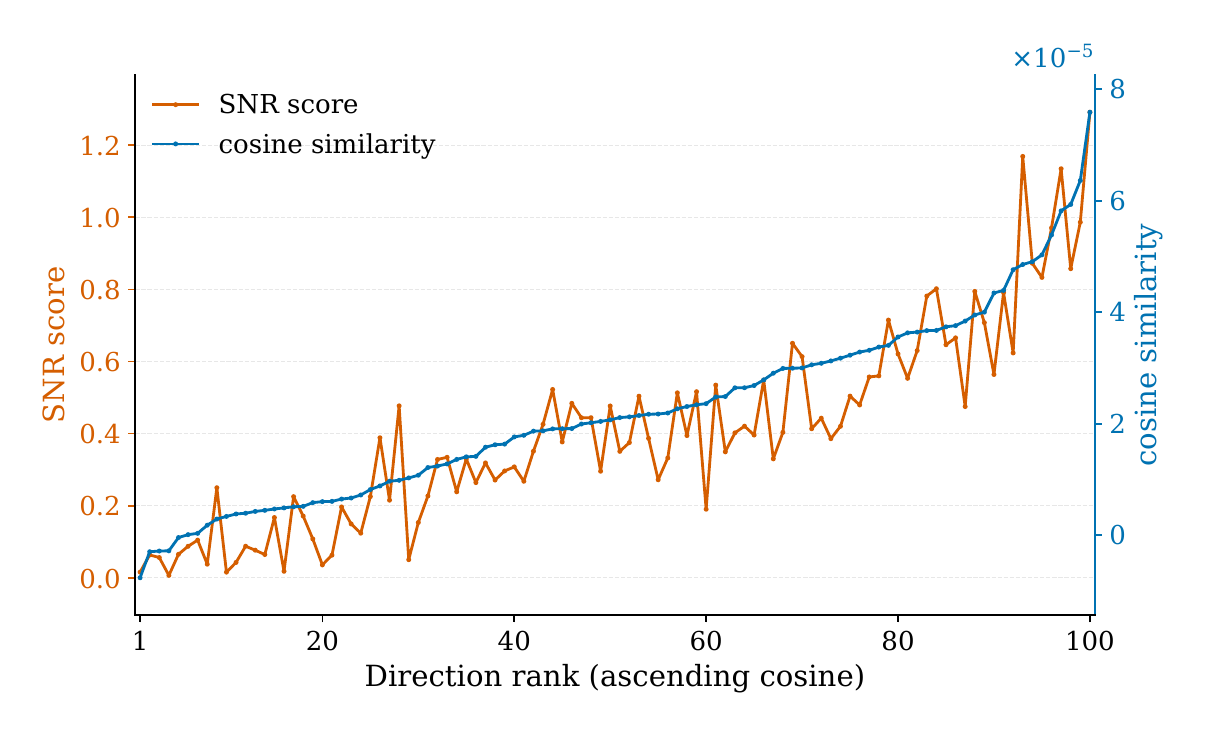}
        \caption{$\alpha=1.0,\quad\beta=1.0$}
        \label{fig:SST2_SNR_1_1}
    \end{subfigure}
    \hfill
    \begin{subfigure}[b]{0.32\linewidth}
        \centering
        \includegraphics[width=\linewidth]{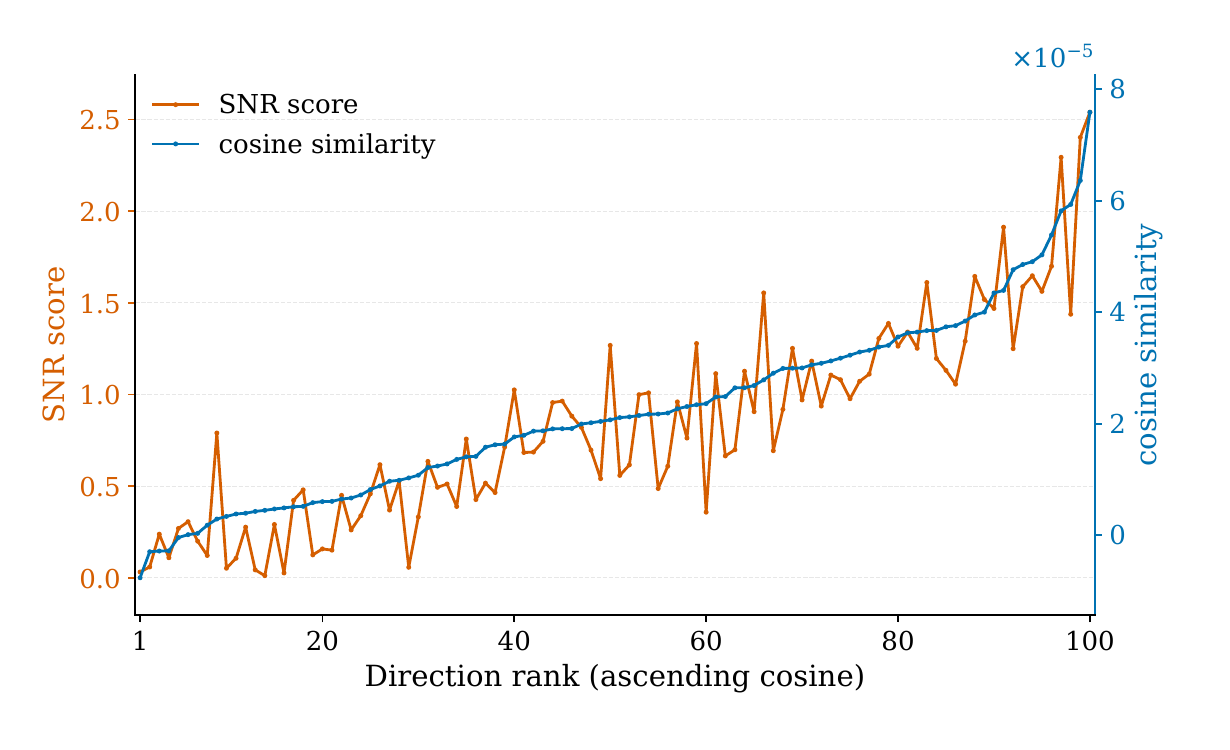}
        \caption{$\alpha=0.75,\quad\beta=0.5$}
        \label{fig:SST2_SNR_0.75_0.5}
    \end{subfigure}
    \hfill
    \begin{subfigure}[b]{0.32\linewidth}
        \centering
        \includegraphics[width=\linewidth]{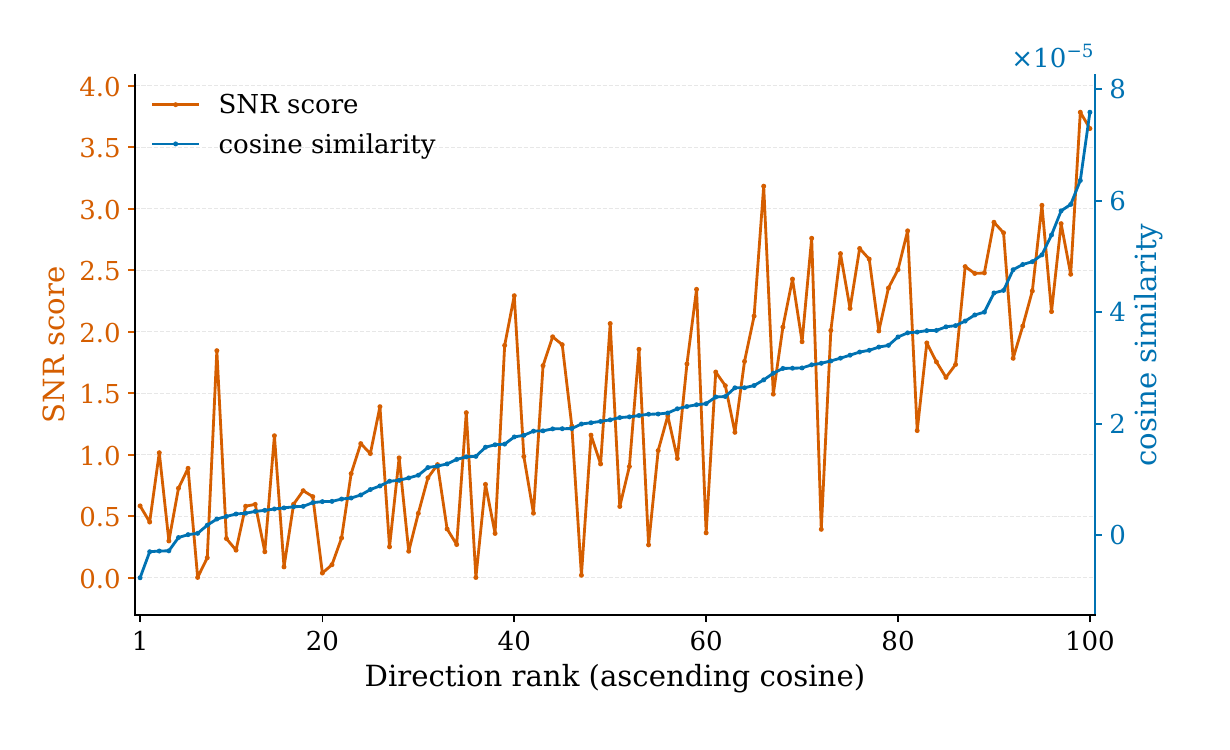}
        \caption{$\alpha=0.25,\quad\beta=0.5$}
        \label{fig:SST2_SNR_0.25_0.25}
    \end{subfigure}
    \caption{Relationship between the SNR score and $\operatorname{cos}(\hat{g}_j, \nabla \mathcal{L}(\theta; \mathcal{B}))$ calculated on SST2. Directions are ranked by $\operatorname{cos}(\hat{g}_j, \nabla \mathcal{L}(\theta; \mathcal{B}))$}
    \label{fig:SST2_SNR}
\end{figure}

\begin{figure}[!htbp]
    \centering
    \begin{subfigure}[b]{0.32\linewidth}
        \centering
        \includegraphics[width=\linewidth]{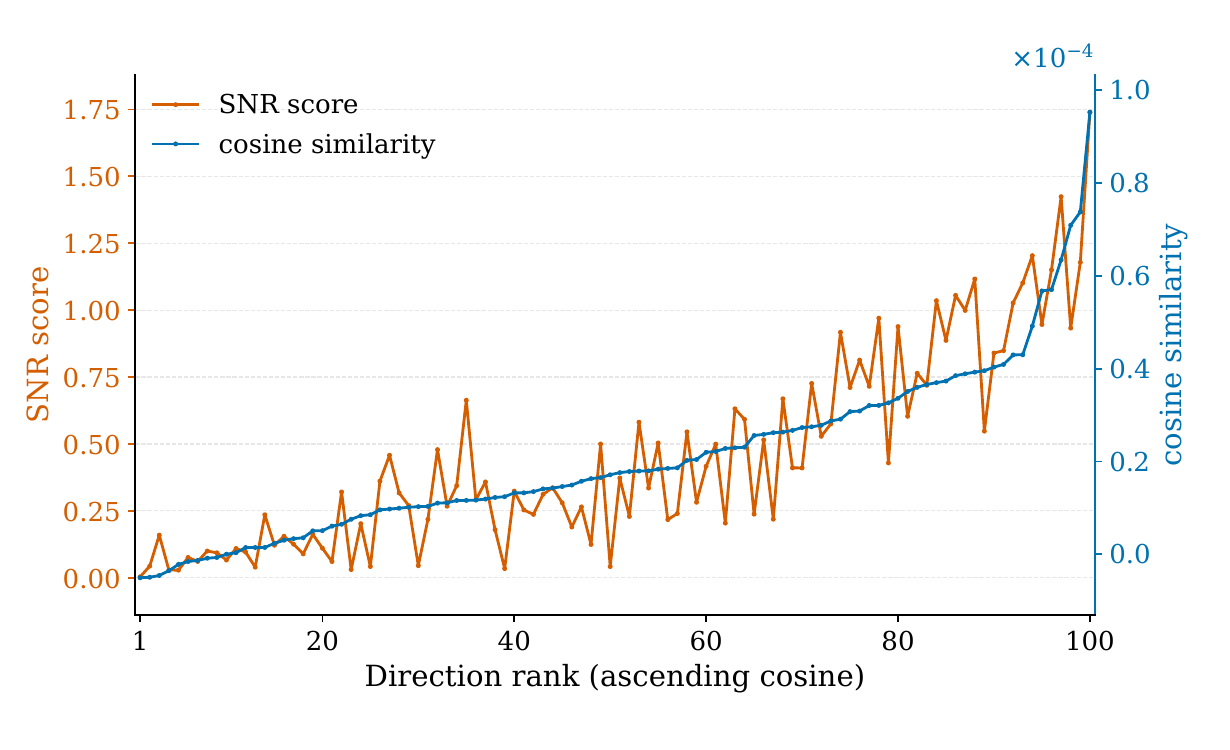}
        \caption{$\alpha=1.0,\quad\beta=1.0$}
        \label{fig:WIC_SNR_1_1}
    \end{subfigure}
    \hfill
    \begin{subfigure}[b]{0.32\linewidth}
        \centering
        \includegraphics[width=\linewidth]{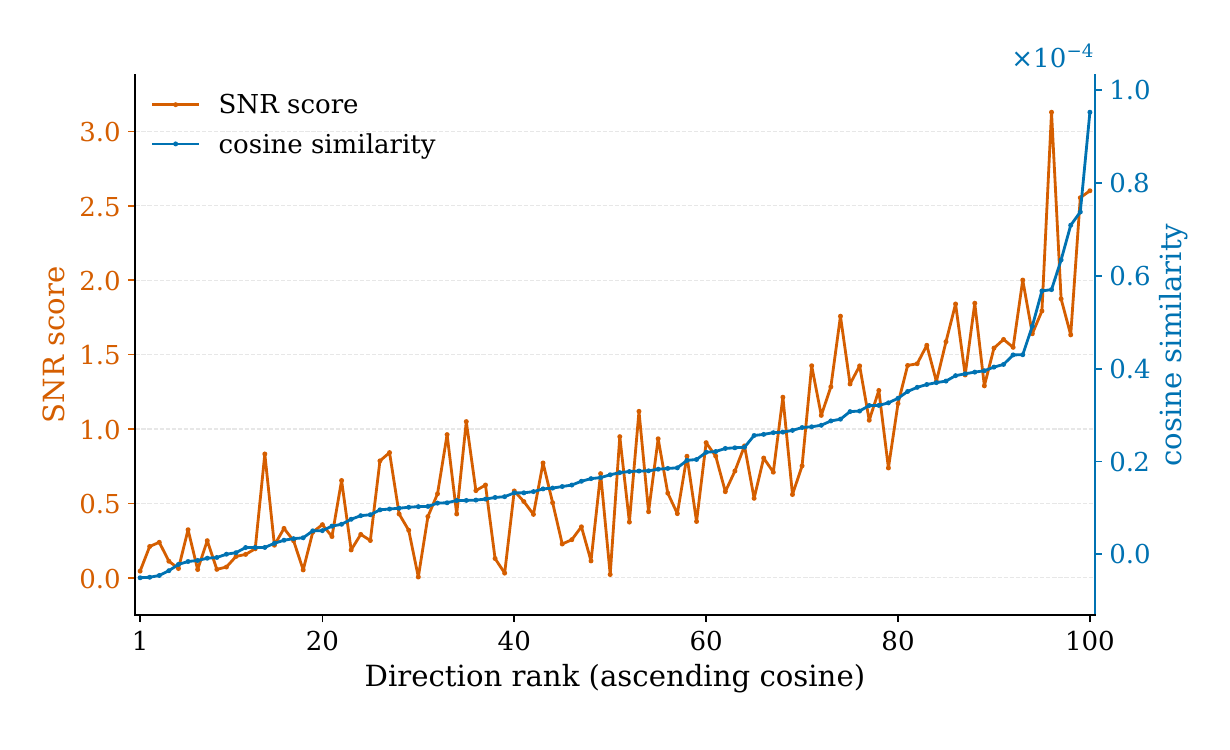}
        \caption{$\alpha=0.75,\quad\beta=0.5$}
        \label{fig:WIC_SNR_0.75_0.5}
    \end{subfigure}
    \hfill
    \begin{subfigure}[b]{0.32\linewidth}
        \centering
        \includegraphics[width=\linewidth]{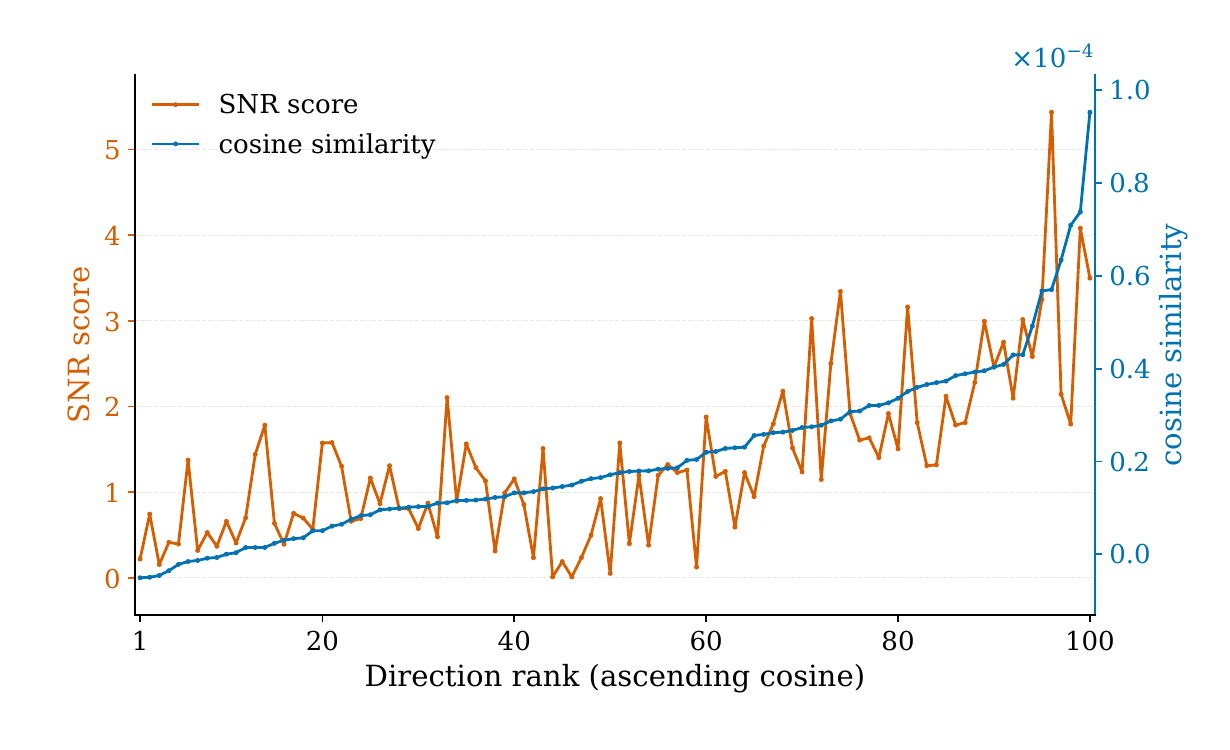}
        \caption{$\alpha=0.25,\quad\beta=0.5$}
        \label{fig:WIC_SNR_0.25_0.25}
    \end{subfigure}
    \caption{Relationship between the SNR score and $\operatorname{cos}(\hat{g}_j, \nabla \mathcal{L}(\theta; \mathcal{B}))$ calculated on WIC. Directions are ranked by $\operatorname{cos}(\hat{g}_j, \nabla \mathcal{L}(\theta; \mathcal{B}))$}
    \label{fig:WIC_SNR}
\end{figure}

\begin{figure}[!htbp]
    \centering
    \begin{subfigure}[b]{0.32\linewidth}
        \centering
        \includegraphics[width=\linewidth]{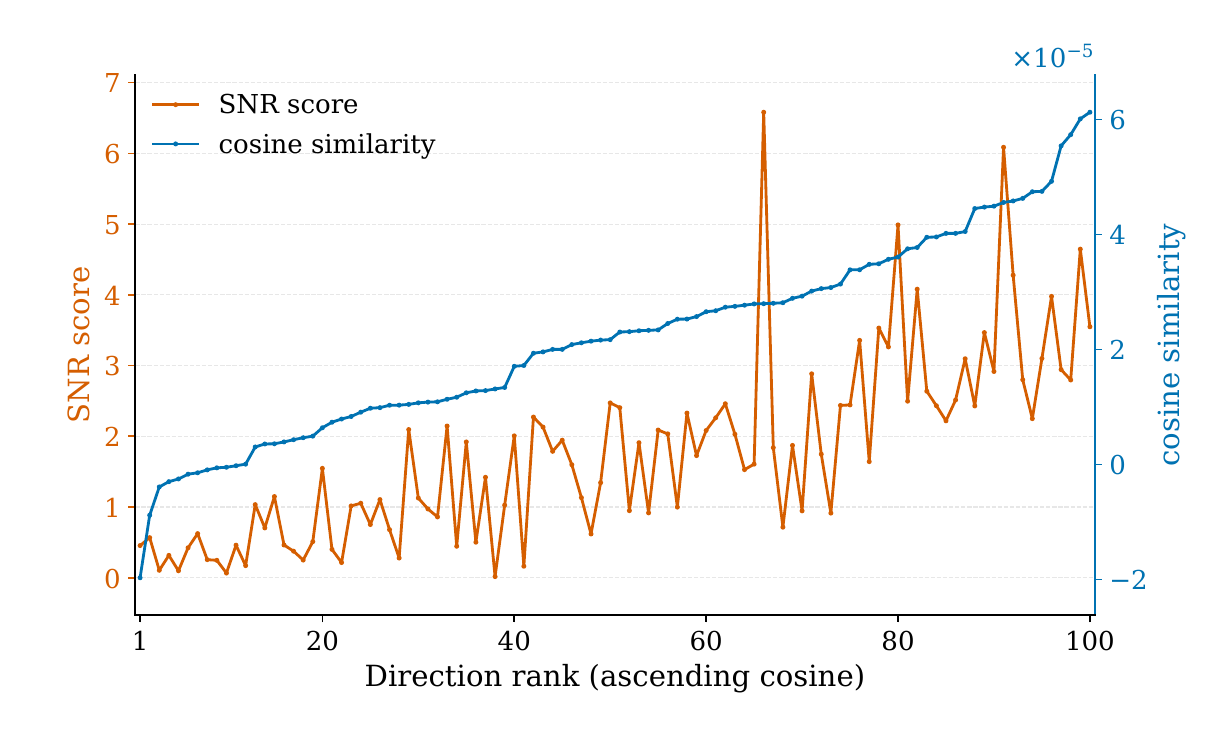}
        \caption{$\alpha=0.75,\quad\beta=0.25$}
        \label{fig:BoolQ_SNR_0.75_0.25}
    \end{subfigure}
    \hfill
    \begin{subfigure}[b]{0.32\linewidth}
        \centering
        \includegraphics[width=\linewidth]{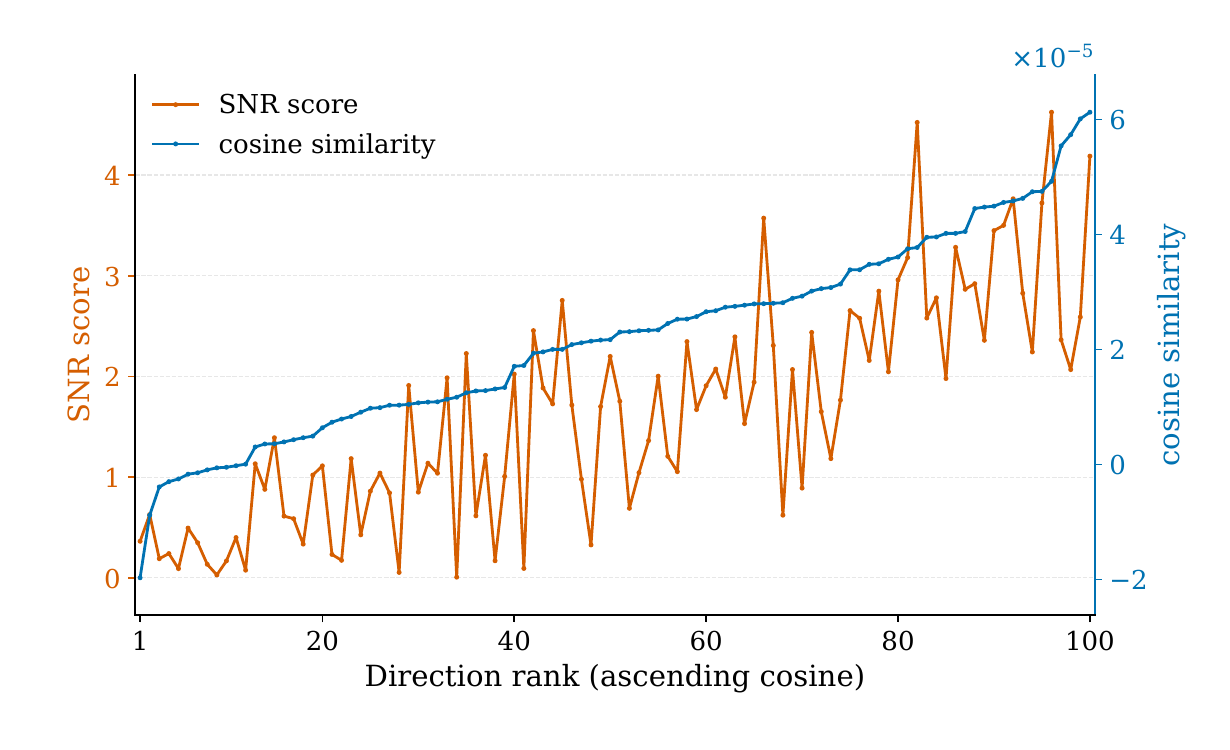}
        \caption{$\alpha=0.5,\quad\beta=0.5$}
        \label{fig:BoolQ_SNR_0.5_0.5}
    \end{subfigure}
    \hfill
    \begin{subfigure}[b]{0.32\linewidth}
        \centering
        \includegraphics[width=\linewidth]{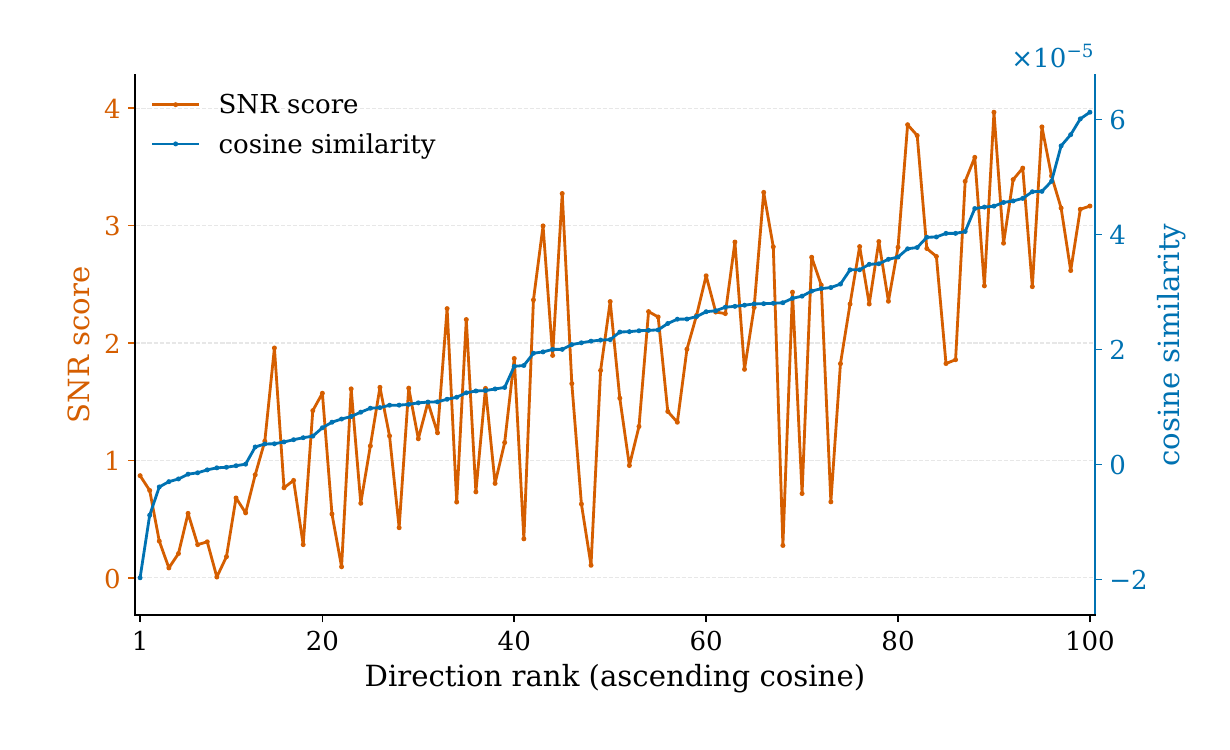}
        \caption{$\alpha=0.25,\quad\beta=0.75$}
        \label{fig:BoolQ_SNR_0.25_0.75}
    \end{subfigure}
    \caption{Relationship between the SNR score and $\operatorname{cos}(\hat{g}_j, \nabla \mathcal{L}(\theta; \mathcal{B}))$ calculated on BoolQ. Directions are ranked by $\operatorname{cos}(\hat{g}_j, \nabla \mathcal{L}(\theta; \mathcal{B}))$}
    \label{fig:BoolQ_SNR}
\end{figure}

We simulated the actual training process by sorting the samples according to their cross-directional standard deviation, then selected samples of varying difficulty using different ratios a and b, and calculated the SNR scores for 100 perturbation directions. We also calculated the cosine similarity between the ZO gradients generated from these 100 directions and the true BP gradients for the current batch. We then ranked the 100 directions from lowest to highest cosine similarity and compared the SNR scores with the cosine similarity; the results are shown in the Figure~\ref{fig:SST2_SNR}-\ref{fig:BoolQ_SNR}.

\FloatBarrier
\section{Detailed Experiment Settings}
\label{app:settings}
\subsection{Detailed Experiment Setting on RoBERTa-large}
For the experiments on Roberta-Large, we tested the results on each task using the hyperparameters shown in the Table~\ref{tab:hyperparameters_Ro} and random seeds of 13, 21, 42, 87, and 100 to ensure the reliability of the results. For all experiments on Roberta-Large, the learning rate is set to a constant. The experimental results for k=16-shot and k=512-shot are presented in the Table~\ref{tab:roberta_complete_results}.
\begin{table}[!htbp]
\centering
\begingroup
\small
\setlength{\tabcolsep}{2pt}
\renewcommand{\arraystretch}{0.95}
\begin{tabular}{@{}lcc@{}}
\toprule
\textbf{Experiment}
& \textbf{Hyperparameters}
& \textbf{Values} \\
\midrule
DiZO
& Batch size
& 64 \\
& Learning rate ($k=16$)
& $7\times10^{-6}$ \\
& Learning rate ($k=512$)
& $3\times10^{-6}$ \\
& $\mu$
& $3\times10^{-3}$ \\
& Hard/Easy ratio ($\alpha,\beta$)
& $\{(1.0,0.75),(0.5,0.3)\}$ \\
& Temperature $\tau$ for softmax
& $1$ \\
& Weight decay
& $$\{0,0.15\}$$ \\
\midrule
MeZO
& Batch size
& 64 \\
& Learning rate ($k=16$)
& ${3\times10^{-6}}$ \\
& Learning rate ($k=512$)
& ${3\times10^{-6}}$ \\
& $\mu$
& $3\times10^{-3}$ \\
& Weight decay
& 0 \\
\bottomrule
\end{tabular}
\endgroup
\caption{The hyperparameter grids used for RoBERTa-large experiments.}
\label{tab:hyperparameters_Ro}
\end{table}

\begin{table}[t]
\centering

\begingroup
\setlength{\tabcolsep}{4pt}
\renewcommand{\arraystretch}{1.08}

\resizebox{\linewidth}{!}{%
\begin{tabular}{@{}lccccccc@{}}
\toprule
\textbf{Task}
& \textbf{SST-2}
& \textbf{SST-5}
& \textbf{SNLI}
& \textbf{MNLI}
& \textbf{RTE}
& \textbf{TREC}
& \textbf{Average} \\
\cmidrule(lr){2-3}
\cmidrule(lr){4-6}
\cmidrule(lr){7-7}
\textbf{Type}
& \multicolumn{2}{c}{sentiment}
& \multicolumn{3}{c}{natural language inference}
& \multicolumn{1}{c}{topic}
& \multicolumn{1}{c}{--} \\
\midrule

Zero-shot
& 79.0
& 35.5
& 50.2
& 48.8
& 51.4
& 32.0
& 49.5 \\

LP ($k=16$)
& 76.0 (2.8)
& 40.3 (1.9)
& 66.0 (2.7)
& 56.5 (2.5)
& 59.4 (5.3)
& 51.3 (5.5)
& 58.3 \\

LP ($k=512$)
& 91.3 (0.5)
& 51.7 (0.5)
& 80.9 (1.0)
& 71.5 (1.1)
& 73.1 (1.5)
& 89.4 (0.5)
& 76.3 \\

\midrule
\multicolumn{8}{@{}l}{Gradient-free methods: $k=16$} \\

\quad MeZO
& 90.5 (1.2)
& 45.5 (2.0)
& 68.5 (3.9)
& 58.7 (2.5)
& 64.0 (3.3)
& 76.9 (2.7)
& 67.4 \\

\quad HiZOO$^\dagger$
& 93.2 (0.8)
& 46.2 (1.1)
& 74.6 (1.3)
& 64.9 (1.7)
& 66.8 (1.2)
& 79.8 (1.3)
& 70.9 \\

\quad FZOO
& \textbf{93.3}
& \textbf{47.6}
& \textbf{75.9}
& 64.9
& \textbf{67.9}
& 78.8
& 71.4 \\

\quad LOZO
& 88.0 (5.8)
& 41.3 (2.8)
& 73.4 (4.0)
& 61.6 (4.6)
& 61.2 (9.1)
& 77.9 (7.4)
& 67.2 \\

\quad DiZO
& 92.5 (1.3)
& 45.6 (2.4)
& 75.2 (3.4)
& \textbf{66.9 (5.9)}
& 65.6 (2.3)
& \textbf{84.8 (3.3)}
& \textbf{71.8} \\

\midrule
\multicolumn{8}{@{}l}{Gradient-free methods: $k=512$} \\

\quad MeZO
& 93.3 (0.7)
& 53.2 (1.4)
& 83.0 (1.0)
& 78.3 (0.5)
& 78.6 (2.0)
& 94.3 (1.3)
& 80.1 \\

\quad HiZOO$^\dagger$
& \textbf{95.5 (0.4)}
& 53.2 (0.9)
& 82.6 (0.7)
& 77.7 (0.6)
& 80.0 (1.5)
& 94.6 (1.1)
& 80.6 \\

\quad FZOO
& 94.2
& 55.1
& 84.6
& 79.9
& 79.1
& 95.6
& 81.4 \\

\quad LOZO
& 94.1 (0.7)
& 53.0 (0.4)
& \textbf{85.4 (0.8)}
& \textbf{80.4 (1.0)}
& 79.7 (2.0)
& 95.5 (0.4)
& 81.4 \\

\quad DiZO
& 94.8 (0.7)
& \textbf{55.4 (1.8)}
& 84.4 (0.6)
& 79.3 (0.7)
& \textbf{80.5 (1.9)}
& \textbf{96.4 (0.6)}
& \textbf{81.8} \\

\bottomrule
\end{tabular}%
}

\endgroup

\caption{
Experimental results on RoBERTa-Large (350M). Results are reported
as mean accuracy, with standard deviations in parentheses. Bold values
indicate the best results among gradient-free methods under the same
$k$ setting. HiZOO$^\dagger$ requires $2\times M$ memory.
}
\label{tab:roberta_complete_results}

\end{table}

\subsection{Detailed Experiment Setting on Large Generative Models}

For the OPT and Llama experiments, we evaluate DiZO on nine language understanding benchmarks: SST-2, RTE, CB, BoolQ, WSC, WiC, MultiRC, COPA, and ReCoRD. These tasks span sentiment classification, natural language inference, question answering, word-sense disambiguation, coreference resolution, commonsense reasoning, and reading comprehension. We consider both full-parameter fine-tuning and parameter-efficient variants based on LoRA and prefix tuning. To ensure a controlled comparison, all methods use identical data splits, prompt templates, training budgets, and evaluation protocols. DiZO and the multi-query MeZO baseline both use $q=4$ perturbation directions, with a mini-batch size of 64 and zero weight decay unless otherwise specified.

The hyperparameters for finetuning OPT and Llama models are shown in Table~\ref{tab:hyperparameters_llama} and~\ref{tab:hyperparameters_OPT}.

\begin{table}[!htbp]
\centering
\begingroup
\small
\setlength{\tabcolsep}{6pt}
\renewcommand{\arraystretch}{0.95}
\begin{tabular}{@{}lcc@{}}
\toprule
\textbf{Experiment}
& \textbf{Hyperparameters}
& \textbf{Values} \\
\midrule
DiZO
& Batch size
& 16 \\
& Learning rate 
& $\{9\times10^{-8},1\times10^{-7},3\times10^{-7}\}$ \\
& $\mu$
& $1\times10^{-3}$ \\
& hard/easy ratio ($\alpha,\beta$)
& $\{(0.5,0.3), (0.75,0.5)\}$ \\
& Temperature $\tau$ for softmax
& $1$ \\
& Weight decay
& $0$ \\
\midrule
MeZO ($q=4$)
& Batch size
& 16 \\
& Learning rate
& $\{9\times10^{-8},1\times10^{-7},3\times10^{-7}\}$ \\
& $\mu$
& $1\times10^{-3}$ \\
& Weight decay
& 0 \\
\bottomrule
\end{tabular}
\endgroup
\caption{The hyperparameter grids used for Llama3-8B experiments.}
\label{tab:hyperparameters_llama}
\end{table}

\begin{table}
\centering
\begingroup
\small
\setlength{\tabcolsep}{2pt}
\renewcommand{\arraystretch}{0.95}
\begin{tabular}{@{}lcc@{}}
\toprule
\textbf{Experiment}
& \textbf{Hyperparameters}
& \textbf{Values} \\
\midrule
DiZO
& Batch size
& 16 \\
& Learning rate 
& $\{1\times10^{-7},5\times10^{-7},7\times10^{-7}\}$ \\
& $\mu$
& $\{8\times10^{-4},1\times10^{-3}\}$ \\
& hard/easy ratio ($\alpha,\beta$)
& $\{(0.75,0.5),(0.5,0.3)\}$ \\
& Temperature $\tau$ for softmax
& $1$ \\
& Weight decay
& $0$ \\
\midrule
DiZO-lora
& Batch size
& 16 \\
& Learning rate
& $\{9\times10^{-6},3\times10^{-5},5\times10^{-5}\}$ \\
& $\mu$
& $1\times10^{-3}$ \\
& hard/easy ratio ($\alpha,\beta$)
& $(0.5,0.3)$ \\
& Temperature $\tau$ for softmax
& $1$ \\
& Weight decay
& 0 \\
\midrule
DiZO-prefix
& Batch size
& 16 \\
& Learning rate
& $\{3\times10^{-3},5\times10^{-3},7\times10^{-3}\}$ \\
& $\mu$
& $1\times10^{-3}$ \\
& hard/easy ratio ($\alpha,\beta$)
& $(0.5,0.3)$ \\
& Temperature $\tau$ for softmax
& $1$ \\
& Weight decay
& 0 \\
\midrule
MeZO ($q=4$)
& Batch size
& 16 \\
& Learning rate
& $\{1\times10^{-7},5\times10^{-7},7\times10^{-7}\}$  \\
& $\mu$
& $1\times10^{-3}$ \\
& Weight decay
& 0 \\
\bottomrule
\end{tabular}
\endgroup
\caption{The hyperparameter grids used for OPT experiments.}
\label{tab:hyperparameters_OPT}
\end{table}

\FloatBarrier
\section{Detailed Memory Overhead Comparison}
\label{app:memory}

We show the detailed numbers of memory overhead comparsion results in Table~\ref{tab:multirc_memory} , which also corresponds to Figure~\ref{fig:memory} in the main text. Table~\ref{tab:multirc_memory} summarizes the GPU memory profiling results. We disable additional memory-saving techniques, such as gradient checkpointing, and use a per-device batch size of 1 to assess the minimum GPU memory required under each optimization setting. GPU memory usage is monitored using NVIDIA's \texttt{nvidia-smi} utility.

\begin{table}[!htbp]
\centering

\begingroup
\small
\setlength{\tabcolsep}{5pt}
\renewcommand{\arraystretch}{1.0}

\begin{tabular}{@{}lccccc@{}}
\toprule
\textbf{Method}
& \textbf{Zero-shot/MeZO (FT)/DiZO (FT)}
& \textbf{HiZOO (FT)}
% & \textbf{HiZOO-L (FT)}
& \textbf{ICL}
& \textbf{Adam (FT)} \\
\midrule

1.3B
& 1$\times$A100 (4 GB)
& 1$\times$A100 (7 GB)
% & 1$\times$A100 (4 GB)
& 1$\times$A100 (6 GB)
& 1$\times$A100 (27 GB) \\

2.7B
& 1$\times$A100 (7 GB)
& 1$\times$A100 (13 GB)
% & 1$\times$A100 (8 GB)
& 1$\times$A100 (8 GB)
& 1$\times$A100 (55 GB) \\

6.7B
& 1$\times$A100 (14 GB)
& 1$\times$A100 (29 GB)
% & 1$\times$A100 (15 GB)
& 1$\times$A100 (16 GB)
& 2$\times$A100 (156 GB) \\

13B
& 1$\times$A100 (26 GB)
& 1$\times$A100 (53 GB)
% & 1$\times$A100 (29 GB)
& 1$\times$A100 (29 GB)
& 4$\times$A100 (316 GB) \\

30B
& 1$\times$A100 (58 GB)
& 2$\times$A100 (118 GB)
% & 1$\times$A100 (64 GB)
& 1$\times$A100 (62 GB)
& 8$\times$A100 (633 GB) \\

66B
& 2$\times$A100 (128 GB)
& 3$\times$A100 (246 GB)
% & 2$\times$A100 (140 GB)
& 2$\times$A100 (134 GB)
& 16$\times$A100 \\
\bottomrule
\end{tabular}

\endgroup

\caption{GPU memory usage on MultiRC with an average sequence length
of 400 tokens. Results for ICL, full-parameter fine-tuning and HiZOO(FT) are
taken from MeZO~\citep{malladi2023fine} and HiZOO~\citep{Zhao_HiZOO}.}
\label{tab:multirc_memory}
\end{table}

\FloatBarrier
\section{Details on the Ablation Studies}
\label{app:ablation}
\subsection{Effect of Hard and Easy Subset Ratios}
\begin{figure}[!htbp]
    \centering

    \begin{subfigure}[t]{0.485\linewidth}
        \centering
        \includegraphics[width=\linewidth]
        {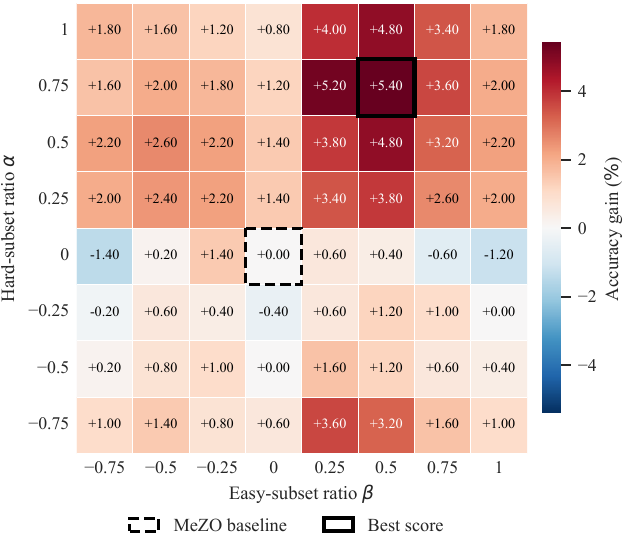}
        \caption{Validation set.}
        \label{fig:alpha_beta_validation}
    \end{subfigure}
    \hfill
    \begin{subfigure}[t]{0.4855\linewidth}
        \centering
        \includegraphics[width=\linewidth]
        {Figures/dizo_ratio_gain_cropped_test.pdf}
        \caption{Test set.}
        \label{fig:alpha_beta_test}
    \end{subfigure}

    \caption{
    Accuracy changes relative to MeZO with $q=4$ under different
    $(\alpha,\beta)$ configurations on SST-2 with OPT-1.3B:
    (a) validation accuracy and (b) test accuracy.
    Each cell reports
    $\Delta\mathrm{Acc}(\alpha,\beta)
    =\mathrm{Acc}(\alpha,\beta)-\mathrm{Acc}(0,0)$
    in percentage points. Positive values indicate improvements over
    uniform weighting. All other experimental settings are held fixed.
    }
    \label{fig:alpha_beta_heatmaps}
\end{figure}

We investigate the sensitivity of DiZO to the proportions of examples used to estimate the signal and noise components of its direction-wise SNR score. For each mini-batch $\mathcal{B}$, examples are ranked by the cross-direction variance $\sigma_{c,i}^{2}=\operatorname{Var}_{z}(\Delta_{\mu,i:})$, with larger values indicating harder examples. For $\mathrm{SNR}j=|S_j|/\sqrt{N_j}$, when $\alpha,\beta>0$, we select the hardest $\alpha$ fraction of examples to form $\mathcal{B}_{hard}$ for computing the numerator and the easiest $\beta$ fraction to form $\mathcal{B}_{easy}$ for computing the denominator. In our experiments, $\alpha$ and $\beta$ may also take negative values to encode reversed selection: $\alpha<0$ selects the easiest $|\alpha|$ fraction for the numerator, whereas $\beta<0$ selects the hardest $|\beta|$ fraction for the denominator. The two subsets are not required to be disjoint and may overlap. When $\alpha=0$ and $\beta\neq0$, we discard the signal component and use the noise-only score $\mathrm{SNR}j=1/N_j$. Conversely, when $\beta=0$ and $\alpha\neq0$, we discard the noise component and use the signal-only score $\mathrm{SNR}j=|S_j|$. When $(\alpha,\beta)=(0,0)$, all directions are assigned equal scores, yielding uniform weights $w_j=1/q$, and the method reduces to the uniform MeZO baseline with $q=4$. For each $(\alpha,\beta)$ configuration, we compute the corresponding direction weights, fine-tune OPT-1.3B on SST-2, and validation and test accuracies. All other experimental settings are held fixed to isolate the effects of $\alpha$ and $\beta$. For ease of comparison, we subtracted MeZO $(q=4)$’s accuracy from the accuracy obtained under each experimental setup and the results are presented in Figure~\ref{fig:alpha_beta_heatmaps} and Table~\ref{tab:alpha_beta_ablation}. 

Figure~\ref{fig:alpha_beta_heatmaps} shows that configurations with $\alpha>0$ and $\beta>0$ generally yield the most consistent improvements. This pattern supports the intended interpretation of the two SNR components: hard examples provide a more informative estimate of directional signal, whereas easy examples provide a more stable estimate of directional inconsistency. Reversing the selection order often reduces accuracy, indicating that the gains do not arise merely from introducing non-uniform direction weights but depend on assigning the appropriate roles to hard and easy examples. Similarly, one-sided variants with $\alpha=0$ or $\beta=0$ produce smaller and less consistent gains, suggesting that the numerator and denominator provide complementary information. These results support their joint use in DiZO. Additional results are provided in the supplementary material.
\begin{table}[!htbp]
\centering
\begingroup
\small
\setlength{\tabcolsep}{8pt}
\renewcommand{\arraystretch}{1.08}

\begin{tabular}{@{}c*{8}{c}@{}}
\toprule
& \multicolumn{8}{c}{$\beta$} \\
\cmidrule(lr){2-9}
$\alpha$
& $-0.75$ & $-0.50$ & $-0.25$ & $0$
& $0.25$ & $0.50$ & $0.75$ & $1.00$ \\
\midrule

\multicolumn{9}{@{}l}{\textit{Validation accuracy (\%)}} \\
$-0.75$
& 86.80 & 87.20 & 86.60 & 86.40
& 89.40 & 89.00 & 87.40 & 86.80 \\
$-0.50$
& 86.00 & 86.60 & 86.80 & 85.80
& 87.40 & 87.00 & 86.40 & 86.20 \\
$-0.25$
& 85.60 & 86.40 & 86.20 & 85.40
& 86.40 & 87.00 & 86.80 & 85.80 \\
$0$
& 84.40 & 86.00 & 87.20 & 85.80
& 86.40 & 86.20 & 85.20 & 84.60 \\
$0.25$
& 87.80 & 88.20 & 88.00 & 87.20
& 89.20 & 89.60 & 88.40 & 87.80 \\
$0.50$
& 88.00 & 88.40 & 88.00 & 87.20
& 89.60 & 90.60 & 89.00 & 88.00 \\
$0.75$
& 87.40 & 87.80 & 87.60 & 87.00
& 91.00 & \textbf{91.20} & 89.40 & 87.80 \\
$1.00$
& 87.60 & 87.40 & 87.00 & 86.60
& 89.80 & 90.60 & 89.20 & 87.60 \\

\midrule
\multicolumn{9}{@{}l}{\textit{Test accuracy (\%)}} \\
$-0.75$
& 88.99 & 89.11 & 88.76 & 88.30
& 90.71 & 90.48 & 88.88 & 89.22 \\
$-0.50$
& 88.42 & 88.65 & 89.11 & 88.76
& 89.79 & 88.88 & 89.11 & 88.88 \\
$-0.25$
& 88.53 & 88.42 & 89.33 & 88.53
& 87.73 & 88.53 & 88.65 & 88.53 \\
$0$
& 87.27 & 88.53 & 88.88 & 88.30
& 88.42 & 88.88 & 87.16 & 85.67 \\
$0.25$
& 90.14 & 89.56 & 90.02 & 89.11
& 90.37 & 90.14 & 90.71 & 90.14 \\
$0.50$
& 89.45 & 89.68 & 90.60 & 88.88
& 90.94 & 90.83 & 90.94 & 90.14 \\
$0.75$
& 89.45 & 89.68 & 89.79 & 88.65
& 91.17 & 91.28 & 90.60 & 89.45 \\
$1.00$
& 90.02 & 89.11 & 88.99 & 88.65
& 91.17 & \textbf{91.40} & 90.83 & 89.68 \\
\bottomrule
\end{tabular}

\endgroup
\caption{
Validation and test accuracies under different
$(\alpha,\beta)$ configurations on SST-2 with OPT-1.3B.
The configuration $(\alpha,\beta)=(0,0)$ corresponds to MeZO
with $q=4$. Bold values indicate the best result on each split.
All other experimental settings are held fixed.
}
\label{tab:alpha_beta_ablation}
\end{table}

\FloatBarrier
\subsection{Effect of the Softmax Temperature}
The softmax temperature $\tau$ controls the concentration of the
normalized direction weights. Specifically, a smaller $\tau$ produces
a sharper distribution that assigns more weight to directions with
high SNR scores, whereas a larger $\tau$ yields a flatter distribution
closer to uniform weighting. To evaluate the sensitivity of DiZO to
this hyperparameter, we vary $\tau$ on RTE and SST-2 while holding
all other experimental settings fixed. As shown in
Table~\ref{tab:temperature_ablation}, concentrating the weights on a
small number of high-SNR directions improves performance on some
datasets, but can lead to less robust performance on others. These
results highlight the importance of using an appropriate temperature
to balance directional selectivity and weight uniformity.
% Required packages:
% \usepackage{booktabs}
% \usepackage{multirow}

\begin{table}[!htbp]
\centering
\begingroup
\small
\setlength{\tabcolsep}{8pt}
\renewcommand{\arraystretch}{1.08}

\begin{tabular}{@{}llcccccc@{}}
\toprule
& & \multicolumn{6}{c}{$\tau$} \\
\cmidrule(lr){2-8}
Dataset & Split
& $0.1$ & $0.5$ & $1$ & $5$ & $10$ & $20$ \\
\midrule

\multirow{2}{*}{RTE}
& Val.  & 63.80 & \textbf{65.40} & 65.00 & 61.80 & 61.40 & 62.20 \\
& Test  & \textbf{67.15} & \textbf{67.15} & 66.43
        & 63.90 & 64.26 & 64.98 \\
\addlinespace[2pt]

\multirow{2}{*}{SST-2}
& Val.  & 90.80 & \textbf{91.20} & 91.00 & 88.20 & 87.00 & 86.80 \\
& Test  & 90.60 & 91.17 & \textbf{91.97} & 90.14 & 88.88 & 88.76 \\

\bottomrule
\end{tabular}

\endgroup
\caption{
Sensitivity of DiZO to the softmax temperature $\tau$ on RTE and SST-2. Validation and test accuracies are reported in percentage points. Bold values indicate the best result for each dataset and
split.}
\label{tab:temperature_ablation}
\end{table}

\end{document}